\ifx\XeTeXversion\undefined\pdfoutput=1\fi
\documentclass{article}

\usepackage{microtype}
\usepackage{graphicx}
\usepackage{subcaption}
\usepackage{booktabs}
\usepackage{multirow}
\usepackage{colortbl}
\usepackage{xcolor}
\usepackage{arydshln}
\usepackage{enumitem}
\usepackage{pifont}
\usepackage{hyperref}

\usepackage[preprint]{icml2027}

\usepackage{newtxtext}
\usepackage{amsmath}
\usepackage{mathtools}
\usepackage{amsthm}
\usepackage[varvw]{newtxmath}
\usepackage[capitalize,noabbrev]{cleveref}

\definecolor{capscolor}{HTML}{D55E00}
\definecolor{capsfill}{HTML}{FBEDE6}
\definecolor{ddcacolor}{HTML}{0072B2}
\definecolor{tpcolor}{HTML}{009E73}
\definecolor{lpcolor}{HTML}{E69F00}
\definecolor{tlmrecolor}{HTML}{CC79A7}
\definecolor{rloocolor}{HTML}{56B4E9}
\definecolor{basecolor}{HTML}{222222}
\definecolor{mutedgray}{HTML}{707070}
\definecolor{softgray}{HTML}{F5F5F5}

\newcommand{\CAPS}{\textsc{CAPS}}
\newcommand{\DDCA}{\textsc{DDCA}}
\newcommand{\RLOO}{\textsc{RLOO}}

\newcommand{\TLMRE}{\textsc{TLMRE}}
\newcommand{\Cset}{\mathcal{C}}
\newcommand{\Wset}{\mathcal{W}}
\newcommand{\E}{\mathbb{E}}
\newcommand{\KL}{\mathrm{KL}}
\newcommand{\R}{\mathbb{R}}
\newcommand{\cmark}{\textcolor{tpcolor}{\ding{52}}}
\newcommand{\xmark}{\textcolor{capscolor!80!black}{\ding{56}}}
\newcommand{\zero}{\textcolor{mutedgray}{0}}
\newcommand{\dsub}[1]{\ensuremath{_{\scriptscriptstyle\textcolor{mutedgray}{\mathrm{#1}}}}}

\theoremstyle{plain}

\newtheorem{proposition}{Proposition}
\newtheorem{lemma}{Lemma}

\theoremstyle{definition}

\theoremstyle{remark}

\setlist[itemize]{leftmargin=1.15em, itemsep=1pt, topsep=1.5pt, parsep=0pt}
\setlist[enumerate]{leftmargin=1.2em, itemsep=1pt, topsep=1.5pt, parsep=0pt}
\AtBeginDocument{%
  \setlength{\abovedisplayskip}{4.5pt plus 1pt minus 1pt}%
  \setlength{\belowdisplayskip}{4.5pt plus 1pt minus 1pt}%
  \setlength{\abovedisplayshortskip}{2.5pt plus 1pt minus 1pt}%
  \setlength{\belowdisplayshortskip}{2.5pt plus 1pt minus 1pt}%
}

\icmltitlerunning{CAPS: Taming Failure Tails in RLVR Without Rewarding Surrender}

\begin{document}

\twocolumn[
\icmltitle{CAPS: Taming Failure Tails in RLVR\\
Without Rewarding Surrender}

\icmlsetsymbol{equal}{*}

\begin{icmlauthorlist}
\icmlauthor{Juntao Xu}{thu}
\icmlauthor{Qichao Zhao}{thu}
\icmlauthor{Zihan Wang}{thu}
\icmlauthor{Ruicheng Zhang}{thu}
\icmlauthor{Zhouyang Jiang}{thu}
\icmlauthor{Hoi Fan Au}{thu}
\icmlauthor{Xinyu Wang}{thu}
\end{icmlauthorlist}

\icmlaffiliation{thu}{Tsinghua University}

\icmlkeywords{Reinforcement Learning with Verifiable Rewards, Efficient Reasoning, Large Reasoning Models, KL Projection, Primal-Dual Optimization}

\vskip 0.25in
]

\printAffiliationsAndNotice{}

\begin{abstract}
Reasoning models trained with reinforcement learning from verifiable rewards (RLVR) spend a large share of their tokens on wrong answers: on DeepSeek-R1-Distill-Qwen-1.5B, failures consume 55\% of per-suite benchmark tokens and 63.5\% of training tokens, nearly $3\times$ longer than correct ones. Effective length shaping must therefore tame failure tails without rewarding surrender. Auditing real RLVR rollouts exposes three breakdowns: charge-all penalties reward the shortest failure in 66\% and 74\% of all-wrong groups even after reward clipping once baselines are subtracted; group std-normalization cancels the length price across non-degenerate uniform groups covering up to 55\% and 71\% of training groups and impairs adaptive controllers; and correct-only methods avoid surrender only by leaving failure tails unpriced and unbudgeted. Viewing bounded zero-sum advantages as target distributions over sampled rollouts, we govern \emph{where target probability mass flows} under one rule: \emph{probability may leave a failure, never enter one}. Formalizing this cap inside a minimum-KL projection yields \textbf{Capped Projection Shaping (\CAPS{})}, an analytic, bounded, zero-sum operator with under 0.1\% advantage overhead that pairs advantage-level failure safety and an exact Jeffreys shortening identity with a scale-invariant, dual-inspired budget controller. Across six math benchmarks on R1-Distill-Qwen-1.5B/7B under identical dimensionless parameters, \CAPS{} cuts tokens 53\% on both scales, reaches top 1.5B accuracy at 58.2\% while matching 7B Base at 68.5\%, slashes 16k truncation, and wins AES at 0.68 and 0.52. As a drop-in, cost-agnostic operator, \CAPS{} extends budgeted RLVR naturally to broader reasoning domains and resource constraints.
\end{abstract}

\section{Introduction}
\label{sec:intro}

Reinforcement learning from verifiable rewards elicits strong multi-step reasoning \citep{guo2025deepseekr1,kimi2025k15}, yet it also induces severe \emph{overthinking} \citep{chen2025overthinking,sui2025survey}. What is often overlooked is that most wasted compute is spent on \emph{failed} attempts rather than verbose solutions. Macro-averaged across GSM8K, MATH500, AMC23, and AIME25, wrong answers account for 55\% of per-suite tokens on DeepSeek-R1-Distill-Qwen-1.5B, averaging 11.7k versus 4.0k tokens for correct ones, while the 19\% of rollouts hitting the 16k ceiling consume 35\% of per-suite tokens. The same skew holds on 7B at 38\% of per-suite tokens on failures and sharpens during RL training, where wrong answers consume 63.5\% and 52.0\% of tokens on 1.5B and 7B with 30\% and 19\% hitting the 8k cap. Overthinking is, to a large extent, \emph{overthinking on the way to a wrong answer}.

\begin{figure*}[t]
\centering
\includegraphics[width=\textwidth]{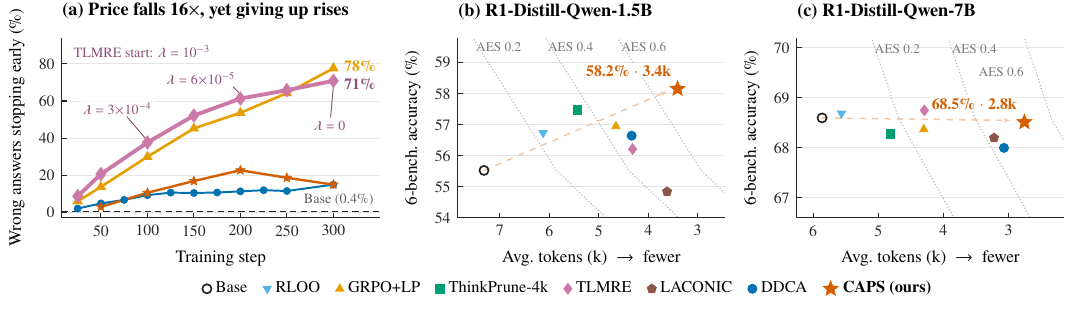}
\vspace{-14pt}
\caption{\textbf{Diagnosis and headline results.}
\textbf{(a)}~On 1.5B competition math, \TLMRE{} cuts its price $16\times$ then to zero, yet wrong guesses under 4k tokens climb from 9\% to 71\% and coupled LP hits 78\%, compared with 0.4\% for Base, while \DDCA{} and \CAPS{} settle at 14.9\%.
\textbf{(b,c)}~Six-benchmark accuracy vs.\ mean tokens with dotted iso-AES contours, with GRPO+LP and \TLMRE{} at pre-collapse checkpoints: \CAPS{} achieves the fewest average tokens and top AES on both backbones.}
\label{fig:hero}
\vspace{-4pt}
\end{figure*}

In group-relative RLVR such as GRPO \citep{shao2024deepseekmath} and RLOO \citep{ahmadian2024rloo}, length shaping determines which responses within a group get reinforced. Existing designs either penalize length on \emph{all} responses or compare length \emph{only among correct} ones. Auditing both on real rollouts and 300-step trajectories in \S\ref{sec:diagnosis} exposes three coupled flaws. First, charge-all penalties such as S-DLP and \TLMRE{} \citep{su2025tlmre} sort failures by length and hand the shortest failure a large positive advantage in 66\% and 74\% of all-wrong groups on 1.5B and 7B. Reward-level clipping cannot fix this without flattening failures: even asymmetric $\min(0,\cdot)$ clipping reinforces the shortest failure in those same 66\% and 74\% of all-wrong groups after baseline subtraction, so failure safety must live at the \emph{advantage} level. Second, GRPO std-normalization cancels any positive length price, up to $\epsilon$-stabilization, across non-degenerate uniform groups with $\mathrm{std}(L)>0$. These cover up to 55\% and 71\% of training groups, out of 65\% and 77\% uniform groups, on 1.5B and 7B. In Figure~\ref{fig:hero}(a), despite a $16\times$ price cut, \TLMRE{}'s short wrong guesses climb from 9\% to 71\%, and coupled LP reaches 78\% even though it never rewards failures. Third, correct-only methods such as \DDCA{} \citep{peng2026ddca} and DRPO \citep{li2026drpo} freeze failures at zero advantage, leaving 64\% and 53\% of training tokens unshaped and unbudgeted, so 1.5B competition truncation swings from 6.4\% to 20.1\% across seeds under \DDCA{}. Existing length shaping thus traps training between rewarding surrender and leaving runaway failure tails unpriced, while std-normalization impairs adaptive price control.

We resolve all three breakdowns by reframing what length shaping actually does. Any zero-sum length advantage bounded below by $-1$ defines a target distribution over sampled responses, moving target probability mass from the uniform empirical distribution toward preferred trajectories. Designing length shaping is therefore about governing \emph{where target probability mass flows} under one clear principle: \textbf{\emph{probability may leave a failure, but may never enter one.}} Enforcing this target cap $q_i \le a_i$ on failures inside a minimum-KL projection uniquely yields \textbf{Capped Projection Shaping (\CAPS{})}. Solved via 1D bisection in under 0.06\% of step time, \CAPS{} finds a dynamic break-even length per group. Short failures freeze at zero advantage so quitting is never rewarded, while long failures and verbose solutions shed mass strictly toward shorter correct answers. Because this operator guarantees advantage-level failure safety, universal boundedness, and monotonic Jeffreys shortening at every price, it pairs naturally with a dual-inspired all-response budget controller that transfers across model scales without retuning.

Our main contributions are:
\begin{enumerate}
\item \textbf{Distributional diagnosis.} Viewing advantages as group target distributions, we quantify three RLVR breakdowns in \S\ref{sec:diagnosis}: baseline defeat of reward clipping, std-norm price cancellation in uniform groups, and unpriced runaway tails under correct-only shaping.
\item \textbf{Capped Projection Shaping.} In \S\ref{sec:method}, we derive \CAPS{} as a capped I-projection with advantage-level failure safety and an exact Jeffreys shortening identity even under active caps, paired with a scale-invariant budget controller.
\item \textbf{Consistent gains across scales and benchmarks.} On R1-Distill-Qwen-1.5B and 7B in \S\ref{sec:exp}, \CAPS{} adds under 0.1\% advantage overhead, cuts tokens 53\% on both scales, leads 1.5B accuracy at 58.2\% while matching 7B Base at 68.5\%, cuts competition truncation 40--48\%, wins all 12 AES pairs, leads RL baselines on 1.5B pass@16, and matches or exceeds Base pass@16 on 7B.
\end{enumerate}

\section{Diagnosis: Why Length Shaping Fails}
\label{sec:diagnosis}

\begin{figure*}[t]
\centering
\includegraphics[width=\textwidth]{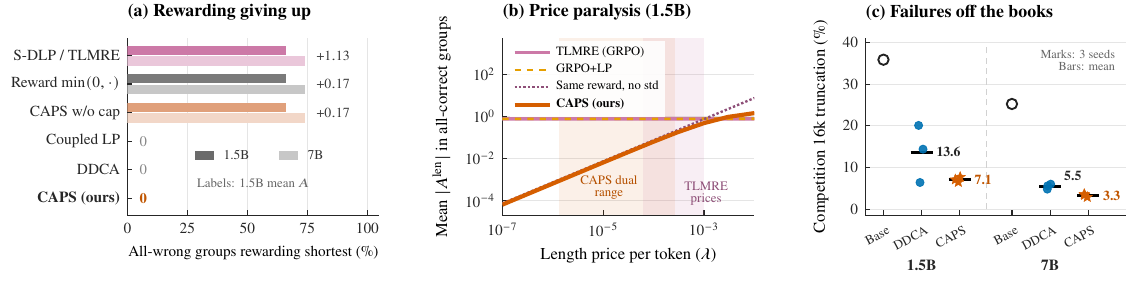}
\vspace{-10pt}
\caption{\textbf{Quantifying all three failure modes on real RLVR rollouts.}
\textbf{(a) Rewarding giving up:} Share of all-wrong groups reinforcing the shortest failure on 1.5B in dark and 7B in light, with 1.5B mean advantage labels. Reward $\min(0,\cdot)$ clipping and \CAPS{} without the cap match S-DLP and \TLMRE{} at 66\% and 74\%.
\textbf{(b) Price paralysis on 1.5B:} Mean $|A^{\mathrm{len}}|$ in all-correct groups vs.\ $\lambda$. GRPO std-norm flattens \TLMRE{} and coupled LP near 0.76, whereas \CAPS{} varies continuously and boundedly.
\textbf{(c) Failures off the books:} Competition 16k truncation per seed at step~300, cut by 48\% on 1.5B and 40\% on 7B under \CAPS{}.}
\label{fig:diagnosis}
\vspace{-4pt}
\end{figure*}

To diagnose length shaping on real RLVR rollouts, we pair step-0 audits over all 2,467 training prompts at $G=8$, temperature $0.6$, and an 8,192-token cap with 300-step trajectories on AMC23, AIME24, and AIME25.

\subsection{Setup and Target-Distribution Equivalence}
\label{sec:setup-notation}

For prompt $x$, we draw $\{y_i\}_{i=1}^G \sim \pi_\theta(\cdot \mid x)$ with verifiable correctness $c_i \in \{0,1\}$, token length $L_i$, and normalized length $\ell_i = L_i / L_0$, with base mean training length $L_0$ of 4,885 on 1.5B and 4,266 on 7B. Let $\Cset = \{i : c_i = 1\}$ with $k = |\Cset|$, $\Wset = \{i : c_i = 0\}$, and $a = \frac{1}{G}\mathbf{1} \in \Delta_G$. To avoid the std-normalization distortion analyzed below, accuracy uses \RLOO{} for $G \ge 2$ \citep{ahmadian2024rloo}:
\begin{equation}
A_i^{\mathrm{acc}} = c_i - \frac{1}{G-1}\sum_{j \neq i} c_j,
\qquad
A_i = A_i^{\mathrm{acc}} + \kappa\, A_i^{\mathrm{len}},
\label{eq:total-adv}
\end{equation}
with $\kappa = 1$. Our goal is a principled length operator $A^{\mathrm{len}}$.

\begin{lemma}[Target-distribution equivalence]
\label{lem:target}
For a fixed rollout group with stop-gradient weights $w \in \R^G$ satisfying $\sum_{i=1}^G w_i = 0$ and $w_i \ge -1$, setting $q = a \odot (1 + w) \in \Delta_G$ yields
\begin{equation}
\begin{aligned}
\tfrac{1}{G}\textstyle\sum_{i=1}^G w_i \nabla_\theta \log \pi_\theta(y_i | x)
= \nabla_\theta \!\Big[&\textstyle\sum_i q_i \log \pi_\theta(y_i | x)\\[-2pt]
&- \textstyle\sum_i a_i \log \pi_\theta(y_i | x)\Big].
\end{aligned}
\label{eq:pg-target}
\end{equation}
Conversely, every $q \in \Delta_G$ defines $w_i = q_i / a_i - 1 = G q_i - 1$.
\end{lemma}

Lemma~\ref{lem:target} shows that any zero-sum length advantage with $w_i \ge -1$ takes a target-projection step from $a$ toward a target $q \in \Delta_G$ \citep{peters2010reps,abdolmaleki2018mpo,qu2026lpo}, recasting advantage design as choosing \emph{where probability mass flows}. Crucially, conservation $\sum_i w_i = 0$ is safety-critical: removing mass from long failures when $\sum_i w_i < 0$ causes the softmax layer to push probability back onto the least-penalized trajectories, namely the \emph{shortest failures}, as proved in \cref{app:lemma1} and reflected in the collapse of \S\ref{sec:ablations}.

\subsection{Three Structural Failure Modes}
\label{sec:diag-three}

\noindent\textbf{Diagnosis I: Rewarding giving up.}
In Table~\ref{tab:audit} and Figure~\ref{fig:diagnosis}(a), all-wrong groups with $k=0$ are the hardest prompts, covering 29\% of groups and 41\% of tokens on 1.5B, and 24\% and 35\% on 7B. Without a correct solution, charge-all penalties $r_i = c_i - \lambda L_i$ such as S-DLP and \TLMRE{} sort failures by length and hand the shortest failure a $+1.13$ or $+1.18$ advantage in \textbf{66\% and 74\%} of all-wrong groups. \emph{Reward-level clipping fails to stop this}: asymmetric $\min(0,\cdot)$ reward clipping shrinks magnitude yet still reinforces the shortest failure in \textbf{66\% and 74\%} of all-wrong groups after mean subtraction, since zero minus a negative mean stays positive. Over 300 steps in Figure~\ref{fig:hero}(a), \TLMRE{}'s share of short wrong rollouts under 4k tokens jumps from 8.7\% to \textbf{70.9\%}, reaching 88.2\% on hard prompts vs.\ 0.4\% for Base. Failure safety is therefore an \emph{advantage-level property} requiring $q_i \le a_i$, not a reward-level one.

\begin{table}[t]
\centering
\caption{\textbf{Step-0 signal audit on real training rollouts} over 2,467 prompts with $G=8$ on 1.5B and 7B. Horizontal rules separate Diagnoses~I--III, exact settings appear in \cref{app:impl}, and Rows~1--3 are identically zero for \DDCA{} and \CAPS{}.}
\label{tab:audit}
\vspace{2pt}
\setlength{\tabcolsep}{2.6pt}
\renewcommand{\arraystretch}{1.16}
\footnotesize
\resizebox{\columnwidth}{!}{%
\begin{tabular}{@{}lccccc@{}}
\toprule
\textbf{Metric (1.5B / 7B)} & \textbf{\TLMRE{}} & \textbf{Rew.\ clip} & \textbf{LP} & \textbf{\DDCA{}} & \cellcolor{capsfill}\textbf{\CAPS{}} \\
\midrule
Wrong reinforced (\%) & \textbf{18.2/24.0} & \textbf{21.4/29.5} & \zero & \zero & \cellcolor{capsfill}\zero \\
All-wrong: min-len (\%) & \textbf{66 / 74} & \textbf{66 / 74} & \zero & \zero & \cellcolor{capsfill}\zero \\
All-wrong: min-len $A$ & \textbf{$+1.13$/$1.18$} & $+0.17$/$0.16$ & \zero & \zero & \cellcolor{capsfill}\zero \\
\midrule
$100\times$ price gain & \textbf{$\times 1.00$/$1.00$} & no price & \textbf{$\times 1.00$/$1.00$} & fixed $\beta$ & \cellcolor{capsfill}$\times 74$/$82$ \\
\midrule
Zero-signal tokens (\%) & 17 / 12 & 17 / 12 & 41 / 35 & \textbf{64 / 53} & \cellcolor{capsfill}42 / 36 \\
\bottomrule
\end{tabular}%
}
\end{table}

\vspace{4.5pt}\noindent\textbf{Diagnosis II: Price paralysis under std-normalization.}
In GRPO with $\hat{A}_i = (r_i - \bar{r})/\mathrm{std}(r)$, correctness cancels in any uniform group where $k=G$ or $k=0$ with $\mathrm{std}(L) > 0$, so dividing by $\mathrm{std}(r) = \lambda\,\mathrm{std}(L)$ eliminates $\lambda$ identically:
\begin{equation}
\hat{A}_i = -\frac{L_i - \bar{L}}{\mathrm{std}(L)},
\quad \text{uniform group, }\forall\,\lambda > 0.
\label{eq:std-cancel}
\end{equation}
Coupled LP suffers the exact same cancellation in all-correct groups while producing zero reward in all-wrong groups. Uniform groups comprise \textbf{65\% and 77\%} of training on 1.5B and 7B. Excluding the 34\% and 26\% of all-wrong groups capped at 8,192 tokens with zero variance still leaves up to \textbf{55\% and 71\%} non-degenerate uniform groups where Eq.~\eqref{eq:std-cancel} cancels $\lambda$ up to $\epsilon$-stabilization. In Table~\ref{tab:audit} and Figure~\ref{fig:diagnosis}(b), sweeping $\lambda$ across $10^{-7}$--$10^{-2}$ yields a near-flat plateau around 0.76 with $\times 1.00$ gain over $[10^{-5}, 10^{-3}]$, mirrored on 7B in \cref{fig:app-diag-supp}, whereas removing std-normalization restores exact linearity. Thus, even as \TLMRE{} cuts $\lambda$ $16\times$ across positive prices in Figure~\ref{fig:hero}(a), the $+1.13$ surrender bonus fires at full strength until $\lambda$ hits zero, and coupled LP hits 77.6\% short wrong guesses. Extending Dr.~GRPO \citep{liu2025drgrpo} and the all-fail shaping-cancellation analysis of \citet{wang2026darkroom}, Eq.~\eqref{eq:std-cancel} shows that \emph{std-normalization impairs outer price controllers across the majority of non-degenerate uniform groups}.

\vspace{4.5pt}\noindent\textbf{Diagnosis III: Failures off the books.}
Correct-only methods such as \DDCA{} and DRPO avoid Diagnosis~I by freezing $A_i^{\mathrm{len}} = 0$ on $\Wset$. In Table~\ref{tab:audit}, this leaves \textbf{64\% and 53\%} of training tokens unshaped and unbudgeted across failures and lone-correct groups, whereas \CAPS{} restricts zero-signal tokens to $k=0$ groups at 41\% and 35\% plus 1\% capped short failures. Because the 8k cap masks runaway failure loops during training in \S\ref{sec:dual-dynamics}, 16k test-time truncation turns into a seed lottery in Figure~\ref{fig:diagnosis}(c). Across three 1.5B seeds, \DDCA{} swings from 6.4\% to 20.1\%, averaging \textbf{13.6\% vs.\ 7.1\%} for \CAPS{}, and 5.5\% vs.\ 3.3\% on 7B. Controlling failure tails thus requires \emph{downward probability flow out of long failures} paired with an all-response budget.

\section{Method: Capped Projection Shaping}
\label{sec:method}

\begin{figure}[t]
\centering
\includegraphics[width=\columnwidth]{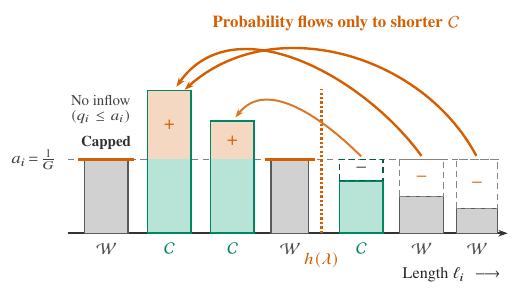}
\vspace{-10pt}
\caption{\textbf{Probability flow under \CAPS{}.} Short failures below $h(\lambda)$ freeze at $a_i$, while long failures and verbose correct answers lose mass strictly to shorter correct answers.}
\label{fig:prob-flow}
\vspace{4pt}
\end{figure}

Guided by Lemma~\ref{lem:target} and Diagnoses~I--III, we now construct \textbf{\CAPS{}} from first principles. Rather than patching rewards, we shape lengths directly on each group's probability simplex: capping failures at $q_i \le a_i$ blocks mass from entering failures, enforcing $\sum_i q_i = 1$ prevents non-conserving backflow, and a minimum-KL projection prices all rollouts. Below, we derive the analytic projection and its guarantees in \S\ref{sec:caps-proj}, pair it with an online budget controller across scales in \S\ref{sec:dual}, and situate prior designs within this space in \S\ref{sec:unification}.

\subsection{The Capped KL Projection}
\label{sec:caps-proj}

Given a prompt group with empirical distribution $a = \frac{1}{G}\mathbf{1}$, normalized lengths $\ell_i = L_i / L_0$, correctness partition $(\Cset, \Wset)$, and per-token price $\lambda \ge 0$ with dimensionless form $\tilde{\lambda} = \lambda L_0$ so that $\tilde{\lambda}\ell_i = \lambda L_i$, we define \textbf{\CAPS{}} as the capped I-projection \citep{csiszar1975iprojection}
\begin{equation}
\begin{aligned}
q^\lambda &= \arg\min_{q \in \Delta_G}\;\; \KL(q \,\|\, a) + \tilde{\lambda}\,\E_{q}[\ell] \\
&\quad\text{s.t.}\quad q_i \le a_i \quad \forall\, i \in \Wset,
\end{aligned}
\label{eq:caps-opt}
\end{equation}
and map $q^\lambda$ into a zero-sum length advantage via Lemma~\ref{lem:target}:
\begin{equation}
A_i^{\mathrm{len}} = \frac{q_i^\lambda}{a_i} - 1 = G\,q_i^\lambda - 1.
\label{eq:caps-adv}
\end{equation}
Every term in Problem~\eqref{eq:caps-opt} plays a clean geometric role: the cap $q_i \le a_i$ guarantees failure safety at the advantage level, simplex conservation $q \in \Delta_G$ prevents non-conserving backflow, the linear cost $\E_q[\ell]$ trims long failures alongside verbose solutions, and KL regularization keeps the update smooth and bounded across all prices. Because $\ell_i$ can be any scalar trajectory cost, the operator itself is cost-agnostic.

\begin{proposition}[Closed-form solution]
\label{prop:closed}
If $k = |\Cset| \ge 1$ and $\lambda > 0$, Problem~\eqref{eq:caps-opt} admits a unique minimizer
\begin{equation}
\frac{q_i^\lambda}{a_i} =
\begin{cases}
\exp\!\big(-\tilde{\lambda}(\ell_i - h)\big), & i \in \Cset,\\[1pt]
\exp\!\big(-\tilde{\lambda}(\ell_i - h)_+\big), & i \in \Wset,
\end{cases}
\label{eq:caps-closed}
\end{equation}
where $(u)_+ = \max(u, 0)$ and the break-even length $h = h(\lambda) \in [\min_{i \in \Cset} \ell_i,\, \max_i \ell_i]$ is the unique root of the strictly increasing function $F(h) = \sum_{i=1}^G q_i^\lambda(h) = 1$. If $k = 0$ or $\lambda = 0$, the unique minimizer is $q^\lambda = a$ with $A^{\mathrm{len}} \equiv \mathbf{0}$.
\end{proposition}

As Figure~\ref{fig:prob-flow} illustrates, correct and failed rollouts differ by a \emph{single positive part} $(\cdot)_+$. The break-even length $h(\lambda)$ partitions each group cleanly: correct rollouts shorter than $h$ gain mass while longer ones lose mass, failures shorter than $h$ freeze at $a_i$ with $A_i^{\mathrm{len}} = 0$, and longer failures pay the same charge as equally long correct answers. All-wrong groups with $k = 0$ stay untouched, enforcing no compression without evidence of a valid solution. Because $F(h)$ is strictly monotone, 1D bisection solves $h(\lambda)$ in $O(G \log(1/\epsilon))$ time in \cref{app:impl}.

\begin{figure*}[t]
\centering
\includegraphics[width=0.95\textwidth]{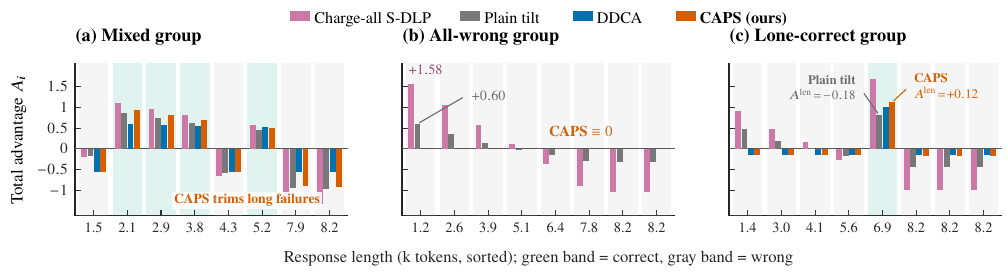}
\vspace{-10pt}
\caption{\textbf{Worked comparison on three canonical 8-response groups.} Green bars show correct rollouts and gray bars show failures, comparing \CAPS{} and plain tilt at $\lambda=0.6/L_0$ with charge-all S-DLP under GRPO std-norm at $1/8192$.
\textbf{(a)~Mixed:} \CAPS{} trims verbose solutions and 7.9k--8.2k failures while freezing short failures at $A^{\mathrm{len}}=0$, whereas \DDCA{} leaves failures untouched.
\textbf{(b)~All-wrong:} Charge-all S-DLP rewards the shortest failure by $+1.58$ and plain tilt gives $+0.60$, while \CAPS{} stays zero.
\textbf{(c)~Lone-correct:} Plain tilt penalizes the sole solution by $-0.18$, whereas \CAPS{} routes mass from the three 8.2k failures to reinforce it by $+0.12$.}
\label{fig:worked}
\vspace{-8pt}
\end{figure*}

\begin{proposition}[Price-independent guarantees]
\label{prop:guarantees}
For every group and every $\lambda \ge 0$, Eq.~\eqref{eq:caps-adv} satisfies four structural guarantees, proved in \cref{app:prop2}:
\begin{enumerate}
\item[(i)] \textbf{Zero-sum and universal bounds:} $\sum_{i=1}^G A_i^{\mathrm{len}} = 0$ and $-1 < A_i^{\mathrm{len}} \le G - 1$, independent of $\lambda$ and the length scale.
\item[(ii)] \textbf{One-way probability flow:} $A_i^{\mathrm{len}} \le 0$ for all $i \in \Wset$ and is non-increasing in length on $\Wset$, with equality iff $\ell_i \le h$ whenever $k \ge 1$ and $\lambda > 0$. Consequently $\sum_{i \in \Cset} A_i^{\mathrm{len}} \ge 0$, the shortest correct rollout has $A^{\mathrm{len}} \ge 0$, and a lone correct rollout with $k=1$ is never penalized.
\item[(iii)] \textbf{Exact Jeffreys shortening identity:}
\begin{equation}
\tilde{\lambda}\big(\E_a[\ell] - \E_{q^\lambda}[\ell]\big) = \KL(q^\lambda \,\|\, a) + \KL(a \,\|\, q^\lambda) \ge 0,
\label{eq:jeffreys}
\end{equation}
with equality iff $q^\lambda = a$, and the expected shortening $\E_a[\ell] - \E_{q^\lambda}[\ell]$ is non-decreasing in $\lambda$.
\item[(iv)] \textbf{Clean endpoints:} $\lambda \to 0$ recovers \RLOO{}. As $\lambda \to \infty$ with $k \ge 1$, transferable mass concentrates on the shortest correct rollouts, shorter failures freeze at $a_i$, and longer ones vanish, while $q^\lambda = a$ when $k=0$.
\end{enumerate}
\end{proposition}

Property~(ii) guarantees that \textbf{target probability mass moves only from failures to correct answers and from longer to shorter correct answers, never into any failure}. This guarantee acts at the advantage and target level, while policy updates also depend on $\pi_\theta$ and $A^{\mathrm{acc}}$. Notably, unlike unconstrained exponential tilting \citep{qu2026lpo}, the Jeffreys identity~\eqref{eq:jeffreys} remains \emph{exact} even when inequality caps are active, because every capped failure satisfies $q_i^\lambda - a_i = 0$ and drops out of both sides in \cref{app:prop2}. Skipping std-norm makes $\lambda$ a continuous, piecewise-smooth, bounded knob, responding $\times 74$ on 1.5B and $\times 82$ on 7B across a $100\times$ sweep in Figure~\ref{fig:diagnosis}(b). Two further propositions, proved in \cref{app:prop3,app:prop4}, isolate the optimality of the KL-projection geometry:

\begin{proposition}[Minimum-intervention optimality]
\label{prop:min-int}
Let $\mathcal{F} = \{q \in \Delta_G : q_i \le a_i\;\forall\,i \in \Wset\}$ and $m_{\min} = \min_{q \in \mathcal{F}} \E_q[\ell]$. For any achievable target length $m_{\min} < m \le \E_a[\ell]$, some $\lambda \ge 0$ makes $q^\lambda$ the unique minimizer of $\KL(q \,\|\, a)$ over $q \in \mathcal{F}$ subject to $\E_q[\ell] \le m$.
\end{proposition}

\begin{proposition}[Small-price limit equals balanced hinge]
\label{prop:linear}
For $k \ge 1$, as $\tilde{\lambda} \to 0$, $A_i^{\mathrm{len}} = \tilde{\lambda} v_i + O(\tilde{\lambda}^2)$, where $v_i = h_0 - \ell_i$ for $i \in \Cset$, $v_i = -(\ell_i - h_0)_+$ for $i \in \Wset$, and $\sum_{i=1}^G v_i = 0$, while $A^{\mathrm{len}} \equiv \mathbf{0}$ for $k=0$.
\end{proposition}

A zero-sum linear hinge penalty is therefore only the first-order truncation of \CAPS{}. The full projection additionally supplies universal boundedness and the price-adaptive break-even threshold $h(\lambda)$, both validated in \S\ref{sec:ablations}. Figure~\ref{fig:worked} contrasts \CAPS{} against prior operators across three canonical groups, with full pass-count and length-gap curves in \cref{fig:app-structure}. Viewed through Lemma~\ref{lem:target}, plugging $A^{\mathrm{len}}$ into Eq.~\eqref{eq:total-adv} implements an exact target projection via Eq.~\eqref{eq:caps-closed} followed by a standard PPO-clip token-mean policy update with KL regularization to $\pi_{\mathrm{ref}}$, requiring zero changes to rollout or clipping infrastructure.

\vspace{-4pt}
\subsection{Budget Controller: Self-Calibrating the Length Price}
\label{sec:dual}

We formulate budgeted RLVR as the constrained optimization problem
\begin{equation}
\max_\theta\; \E_{\pi_\theta}\big[c(x, y)\big]
\;\;\text{s.t.}\;\;
\E_{\pi_\theta}\big[L(y)\big] \le B = \rho\, L_0,
\label{eq:cmdp}
\end{equation}
and adapt the dimensionless price $\tilde{\lambda} = \lambda L_0$ online via a dual-inspired multiplicative controller \citep{kivinen1997eg}:
\begin{equation}
\tilde{\lambda}_{t+1} = \Pi_{[\tilde{\lambda}_{\min},\,\tilde{\lambda}_{\max}]}\!\Big(\tilde{\lambda}_t \exp\!\big(\eta\,(\bar{L}_t / B - 1)\big)\Big),
\label{eq:dual-update}
\end{equation}
where $\bar{L}_t$ averages token length over \emph{all} responses in batch~$t$, including failures. Because $\tilde{\lambda} = \lambda L_0$ is dimensionless, Eqs.~\eqref{eq:caps-closed} and~\eqref{eq:dual-update} transfer identically across 1.5B and 7B with $\rho = 0.7$, $\eta = 0.1$, $\tilde{\lambda}_0 = 0.1145$, and $[\tilde{\lambda}_{\min}, \tilde{\lambda}_{\max}] = [0.00636, 1.272]$. Budget control is advantage-safe and responsive under \CAPS{}: Proposition~\ref{prop:guarantees} holds at every price so high $\lambda$ never rewards fast failure, Eq.~\eqref{eq:jeffreys} ensures smooth relaxation as $\lambda$ unwinds, and counting failures in $\bar{L}_t$ matches Eq.~\eqref{eq:caps-closed}. In Algorithm~\ref{alg:caps} and \cref{tab:overhead}, the operator adds roughly 30\,ms to a 52--67\,s step, or just \textbf{0.04--0.06\%} overhead.

\begin{algorithm}[t]
\caption{\CAPS{} (Capped Projection Shaping)}
\label{alg:caps}
\footnotesize
\begin{algorithmic}[1]
\STATE \textbf{Input:} $\pi_\theta, \pi_{\mathrm{ref}}, \kappa, \rho, \eta, L_0$, $\tilde{\lambda}_0 \!\in\! [\tilde{\lambda}_{\min},\tilde{\lambda}_{\max}]$; $B\!\leftarrow\!\rho L_0$, $\tilde{\lambda}\!\leftarrow\!\tilde{\lambda}_0$.
\FOR{$t = 1, \dots, T$}
  \STATE Sample prompts and $G$ rollouts/prompt; verify $c_i$; $\ell_i \leftarrow L_i / L_0$.
  \FOR{each group}
    \STATE $A^{\mathrm{acc}} \leftarrow \mathrm{RLOO}(c)$ via Eq.~\eqref{eq:total-adv}.
    \STATE If $k=0$: $A^{\mathrm{len}} \leftarrow \mathbf{0}$; else solve $\sum_i q_i^\lambda(h)=1$ via 1D bisection using $\tilde{\lambda}$ and set $A^{\mathrm{len}} \leftarrow q^\lambda / a - 1$.
    \STATE $A \leftarrow A^{\mathrm{acc}} + \kappa A^{\mathrm{len}}$ (broadcast to tokens).
  \ENDFOR
  \STATE PPO-clip token-mean update with $\KL(\pi_\theta \,\|\, \pi_{\mathrm{ref}})$ loss.
  \STATE $\tilde{\lambda} \leftarrow \mathrm{clip}\!\big(\tilde{\lambda}\exp(\eta(\bar{L}_t/B - 1)),\,\tilde{\lambda}_{\min},\,\tilde{\lambda}_{\max}\big)$ using all-rollout $\bar{L}_t$.
\ENDFOR
\end{algorithmic}
\vspace{-2pt}
\end{algorithm}

\vspace{-4pt}
\subsection{One Projection Unifies the Design Space}
\label{sec:unification}

\begin{table}[!t]
\centering
\caption{\textbf{Design-space comparison around \CAPS{}.} ``No $\Wset$ bonus'' requires $A_i^{\mathrm{len}} \le 0$ on failures, ``Diff.\ on $\Wset$'' penalizes long failures more than short ones, and ``Budget ctrl'' denotes an online length-budget controller, whereas \TLMRE{} adapts via accuracy feedback.}
\label{tab:unify}
\vspace{1pt}
\setlength{\tabcolsep}{2.8pt}
\renewcommand{\arraystretch}{1.00}
\footnotesize
\resizebox{\columnwidth}{!}{%
\begin{tabular}{@{}llccc@{}}
\toprule
\textbf{Prior design} & \textbf{Relation to \CAPS{}} & \textbf{No $\Wset$} & \textbf{Diff.} & \textbf{Budget} \\
& & \textbf{bonus} & \textbf{on $\Wset$} & \textbf{ctrl} \\
\midrule
Correct-only (\DDCA{}) & Tightened cap $q_i = a_i$ & \cmark & \xmark & \xmark \\
Reward $\min(0,\cdot)$ clip & Reward proxy for $q_i \le a_i$ & \xmark & \cmark & \xmark \\
Charge-all (\TLMRE{}) & std cancels $\lambda$, acc.\ ctrl & \xmark & \cmark & \xmark \\
Linear / hinge & Small-$\tilde{\lambda}$ limit (Prop.~\ref{prop:linear}) & \xmark/\cmark & \cmark & \xmark \\
Clipped dual (Leash) & Uniform floor + dual & \cmark & \xmark & \cmark \\
Hinge dual (LACONIC) & Dual on excess $(L-B)_+$ & \xmark & \cmark & \cmark \\
\rowcolor{capsfill}
\textbf{\CAPS{} (Ours)} & \textbf{Capped KL proj.\ + ctrl} & \cmark & \cmark & \cmark \\
\bottomrule
\end{tabular}%
}
\end{table}

\begin{table*}[t]
\centering
\caption{\textbf{Main results across six math benchmarks.} Pass@1 accuracy (\%), mean tokens (\#Tok, including failures), 6-benchmark average, and AES versus Base, with gray subscripts showing deltas relative to Base. Best is \textbf{bold} and second is \underline{underlined}, with $^\dagger$ marking early-stopped pre-collapse checkpoints and dashed lines separating unpenalized from length-shaped methods.}
\label{tab:main}
\vspace{2pt}
\resizebox{\textwidth}{!}{%
\setlength{\tabcolsep}{2.4pt}
\renewcommand{\arraystretch}{0.98}
\scriptsize
\begin{tabular}{@{}l @{\hspace{6pt}} rr @{\hspace{7.5pt}} rr @{\hspace{7.5pt}} rr @{\hspace{7.5pt}} rr @{\hspace{7.5pt}} rr @{\hspace{7.5pt}} rr @{\hspace{8.5pt}} rrr@{}}
\toprule
\multirow{2}{*}{\textbf{Method}} & \multicolumn{2}{c}{\textbf{GSM8K}} & \multicolumn{2}{c}{\textbf{MATH500}} & \multicolumn{2}{c}{\textbf{AMC23}} & \multicolumn{2}{c}{\textbf{AIME25}} & \multicolumn{2}{c}{\textbf{Minerva}} & \multicolumn{2}{c}{\textbf{Olympiad}} & \multicolumn{3}{c}{\textbf{Average}} \\
\cmidrule(lr{6pt}){2-3}\cmidrule(lr{6pt}){4-5}\cmidrule(lr{6pt}){6-7}\cmidrule(lr{6pt}){8-9}\cmidrule(lr{6pt}){10-11}\cmidrule(lr{6pt}){12-13}\cmidrule(l{1pt}){14-16}
& Acc & \#Tok & Acc & \#Tok & Acc & \#Tok & Acc & \#Tok & Acc & \#Tok & Acc & \#Tok & Acc & \#Tok & AES \\
\midrule
\multicolumn{16}{c}{\textit{DeepSeek-R1-Distill-Qwen-1.5B}} \\
\midrule
Base & 82.1 & 2,320 & \underline{84.3} & 4,871 & 66.1 & 8,134 & \underline{23.8} & 12,273 & 32.6 & 7,121 & 44.3 & 9,213 & 55.5 & 7,322 & 0.00 \\
\RLOO{} & \underline{85.2} & 1,934 & 83.8 & 4,023 & 69.7 & 6,792 & 22.1 & 11,017 & \textbf{34.6} & 5,130 & 45.1 & 7,866 & 56.7\dsub{+1.2} & 6,127\dsub{-16\%} & 0.23 \\
\addlinespace[1pt]\hdashline\addlinespace[1.5pt]
GRPO+LP$^\dagger$ & 85.1 & 1,029 & 83.2 & 2,926 & 72.5 & 5,062 & 22.1 & 9,167 & 33.1 & 3,372 & \textbf{45.7} & 6,370 & 57.0\dsub{+1.4} & 4,654\dsub{-36\%} & 0.44 \\
ThinkPrune-4k & \underline{85.2} & 1,385 & 84.2 & 3,668 & \underline{73.1} & 5,885 & 22.9 & 10,133 & 34.1 & 4,456 & \underline{45.3} & 7,079 & \underline{57.5}\dsub{+1.9} & 5,434\dsub{-26\%} & 0.36 \\
\TLMRE{}$^\dagger$ & 84.3 & 1,045 & 83.8 & 2,824 & 69.2 & 4,690 & 20.8 & 8,374 & 33.9 & \underline{3,157} & 45.2 & 5,807 & 56.2\dsub{+0.7} & 4,316\dsub{-41\%} & 0.45 \\
LACONIC & 84.7 & 1,201 & 82.0 & \underline{2,331} & 69.2 & \textbf{3,347} & 19.6 & \textbf{5,839} & 30.6 & 3,989 & 43.0 & \underline{5,010} & 54.8\dsub{-0.7} & \underline{3,620}\dsub{-51\%} & 0.44 \\
\DDCA{} & 84.8 & \underline{891} & 83.5 & 2,470 & 72.2 & 4,107 & 22.3 & 8,960 & 32.6 & 4,571 & 44.5 & 5,013 & 56.6\dsub{+1.1} & 4,335\dsub{-41\%} & \underline{0.47} \\
\rowcolor{capsfill}
\textbf{\CAPS{} (Ours)} & \textbf{85.4} & \textbf{818} & \textbf{84.5} & \textbf{2,169} & \textbf{73.8} & \underline{3,512} & \textbf{25.8} & \underline{6,928} & \underline{34.2} & \textbf{2,536} & 45.2 & \textbf{4,482} & \textbf{58.2}\dsub{+2.6} & \textbf{3,407}\dsub{-53\%} & \textbf{0.68} \\
\midrule
\multicolumn{16}{c}{\textit{DeepSeek-R1-Distill-Qwen-7B}} \\
\midrule
Base & 92.1 & 1,733 & 91.5 & 3,795 & \textbf{88.7} & 5,729 & \underline{36.3} & 11,102 & 45.1 & 5,203 & \textbf{57.9} & 7,617 & 68.6 & 5,863 & 0.00 \\
\RLOO{} & 92.3 & 1,578 & 91.2 & 3,633 & \underline{88.3} & 5,498 & \textbf{36.5} & 10,699 & 46.5 & 4,671 & 57.3 & 7,313 & \underline{68.7}\dsub{+0.1} & 5,565\dsub{-5\%} & 0.05 \\
\addlinespace[1pt]\hdashline\addlinespace[1.5pt]
GRPO+LP$^\dagger$ & 91.9 & 1,017 & 91.5 & 2,669 & 87.3 & 4,124 & 35.2 & 9,137 & \underline{46.7} & 3,125 & \underline{57.6} & 5,738 & 68.4\dsub{-0.2} & 4,302\dsub{-27\%} & 0.25 \\
ThinkPrune-4k & \underline{92.5} & 1,276 & 91.4 & 3,080 & 87.2 & 4,674 & 35.8 & 9,567 & 45.6 & 3,828 & 57.2 & 6,453 & 68.3\dsub{-0.3} & 4,813\dsub{-18\%} & 0.16 \\
\TLMRE{}$^\dagger$ & \textbf{92.6} & 1,041 & \textbf{91.8} & 2,639 & 87.8 & 4,212 & 36.0 & 8,992 & \textbf{47.0} & 3,056 & 57.3 & 5,819 & \textbf{68.8}\dsub{+0.2} & 4,293\dsub{-27\%} & 0.27 \\
LACONIC & 92.1 & \underline{721} & 91.5 & 2,011 & 88.1 & 3,613 & 35.2 & \underline{6,586} & 45.3 & 1,977 & 57.0 & 4,428 & 68.2\dsub{-0.4} & 3,223\dsub{-45\%} & 0.42 \\
\DDCA{} & 92.2 & 730 & 91.5 & \underline{1,868} & 86.3 & \underline{3,052} & 35.4 & 6,874 & 45.7 & \underline{1,891} & 56.9 & \underline{4,007} & 68.0\dsub{-0.6} & \underline{3,070}\dsub{-48\%} & \underline{0.43} \\
\rowcolor{capsfill}
\textbf{\CAPS{} (Ours)} & 92.2 & \textbf{709} & \underline{91.6} & \textbf{1,765} & 87.5 & \textbf{2,797} & 36.0 & \textbf{5,794} & 46.4 & \textbf{1,744} & 57.4 & \textbf{3,729} & 68.5\dsub{-0.1} & \textbf{2,756}\dsub{-53\%} & \textbf{0.52} \\
\bottomrule
\end{tabular}%
}
\vspace{-5pt}
\end{table*}

Table~\ref{tab:unify} contrasts \CAPS{} with prior length-shaping designs along three structural axes. Tightening our inequality cap $q_i \le a_i$ to equality $q_i = a_i$ recovers the correct-only failure-freeze constraint shared by \DDCA{} and DRPO, at the cost of leaving failure tails unpriced. Taking $\tilde{\lambda} \to 0$ recovers linear hinge penalties without universal bounds, while clipped primal--dual rewards such as Leash floor all failures uniformly without distinguishing long failures from short ones. Unlike rank-step heuristics such as \DDCA{}, \CAPS{} varies continuously with actual token savings via $e^{-\tilde{\lambda}\ell_i}$ in \cref{fig:app-structure}, induces pass-rate scaling implicitly, and self-calibrates via its budget controller.

\section{Experiments}
\label{sec:exp}

\subsection{Experimental Setup}
\label{sec:exp-setup}

\noindent\textbf{Training and baselines.}
Following \citet{peng2026ddca}, we train \emph{DeepSeek-R1-Distill-Qwen-1.5B} and \emph{7B} \citep{guo2025deepseekr1} on the 2,467-prompt PRIME AIME--AMC subset \citep{cui2025prime} for 300 steps in \texttt{verl}+\texttt{vLLM} on H200 GPUs, with 8 prompts per step, $G=8$, temperature $0.6$, and an 8,192-token limit in \cref{tab:hparams}. \CAPS{} transfers identical dimensionless dual hyperparameters across both scales. We compare against Base, \RLOO{}, GRPO+LP with $r = c(1 - L/8192)$, ThinkPrune-4k \citep{hou2025thinkprune}, \TLMRE{} \citep{su2025tlmre}, LACONIC \citep{liu2026laconic} ported at matched budget $B = 0.7 L_0$, and \DDCA{} with $\beta = 0.2$ under identical code, data, decoding, and verification. Because unguarded GRPO+LP and \TLMRE{} collapse over 300 steps in Figure~\ref{fig:hero}(a), we report early-stopped pre-collapse checkpoints, marked with $^\dagger$, as strong baselines.

\vspace{4.5pt}\noindent\textbf{Evaluation.}
We evaluate on six math benchmarks at temperature $0.6$, top-$p$ $0.95$, and a 16,384-token ceiling: GSM8K \citep{cobbe2021gsm8k}, MATH500 \citep{lightman2023math500}, Minerva Math \citep{lewkowycz2022minerva}, and OlympiadBench \citep{he2024olympiadbench} at $4\times$ sampling, plus AMC23 and AIME25 at $16\times$. We report pass@1 accuracy, mean generated tokens across all rollouts including failures, and the standard Accuracy--Efficiency Score AES \citep{luo2025o1pruner} with asymmetric $3/5$ accuracy weights. Diagnostics in \S\ref{sec:where-tokens}--\S\ref{sec:dual-dynamics} and \cref{app:results} analyze the four-suite \emph{avg4} of GSM8K, MATH500, AMC23, and AIME25, plus AIME24 pass@$K$ in Table~\ref{tab:passk-main} for 1.5B and \cref{tab:passk} for 7B.

\subsection{Main Results}
\label{sec:main-results}

\begin{figure*}[t]
\centering
\includegraphics[width=\textwidth]{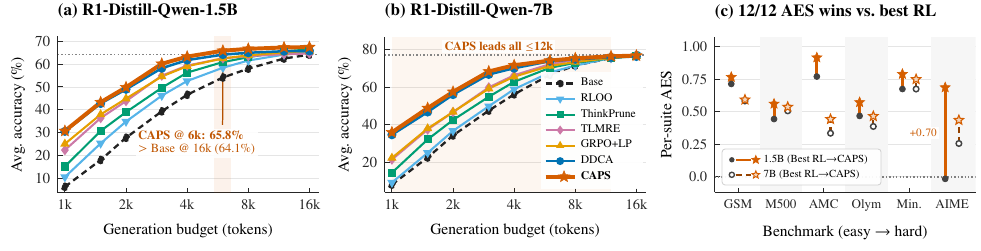}
\vspace{-15pt}
\caption{\textbf{Post-hoc budgets on avg4 and per-benchmark AES across all six suites.} \textbf{(a,b)}~\CAPS{} leads 1.5B across all 1k--16k budgets, beating 16k Base at 6k, and leads all plotted baselines on 7B across every budget up to 12k. \textbf{(c)}~Across all 12 benchmark--scale pairs from Table~\ref{tab:main}, \CAPS{} beats the strongest of all six RL baselines in AES on every suite, widening margins on hard math by up to $+0.70$ on 1.5B AIME25.}
\label{fig:budget}
\vspace{-6pt}
\end{figure*}

Table~\ref{tab:main} and Figure~\ref{fig:hero}(b,c) show strong efficiency gains across all six suites: \CAPS{} combines the lowest average token count with strong accuracy, attaining top AES on both scales. On 1.5B, \CAPS{} cuts tokens \textbf{53\%} from Base, 7,322 to 3,407, with the \textbf{highest accuracy} at 58.2\%, up 2.6 pts, and top AES at \textbf{0.68} vs.\ 0.47 for \DDCA{}, 0.45 for \TLMRE{}, and 0.44 for LACONIC. On 7B, transferring identical dimensionless parameters zero-shot, \CAPS{} matches Base at 68.5\% vs.\ 68.6\% while cutting length \textbf{53\%} to 2,756 tokens for top AES at \textbf{0.52} vs.\ 0.43 for \DDCA{}, 0.42 for LACONIC, and $\le 0.27$ for others.

These gains hold across arithmetic, competition, STEM, and olympiad math. On 1.5B, \CAPS{} leads accuracy on GSM8K at \textbf{85.4\%}, MATH500 at \textbf{84.5\%}, AMC23 at \textbf{73.8\%}, and AIME25 at \textbf{25.8\%} with the lowest average length. Although LACONIC is shorter on 1.5B AMC23 and AIME25, it loses 4.6 and 6.2 pts there, falls below Base avg6 at 54.8\%, and collapses on a second seed to 50.2\%. On 7B, \CAPS{} is shortest on all six suites, beating LACONIC by 467 tokens and \DDCA{} by 314 while matching Base and beating it by \textbf{+3.8 pts} at 8k on avg4.

\subsection{Where Do the Saved Tokens Come From?}
\label{sec:where-tokens}

\noindent\textbf{Leading accuracy under tight generation budgets.}
Under hard post-hoc token caps in Figure~\ref{fig:budget}, \CAPS{} leads on 1.5B at \emph{every} budget from 1k to 16k, scoring 49.9\% vs.\ 49.0\% at 2k, 63.2\% vs.\ 61.7\% at 4k, and 66.6\% vs.\ 64.9\% at 8k, and \textbf{surpasses 16k Base's 64.1\% already at 6k with 65.8\%}. On 7B, \CAPS{} leads all plotted baselines across every budget up to 12k, hitting 68.4\% at 3k vs.\ 66.8\% for \DDCA{} and 47.6\% for Base, and 75.4\% at 8k, finishing \emph{correct} reasoning faster under tight caps.

\begin{figure}[t]
\centering
\includegraphics[width=0.95\columnwidth]{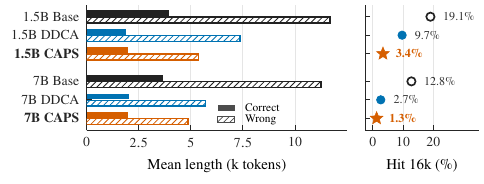}
\vspace{-10pt}
\caption{\textbf{Token decomposition on avg4,} macro-averaged across suites. \emph{Left:} Solid correct vs.\ hatched wrong length. \emph{Right:} 16k truncation. \CAPS{} and \DDCA{} match on correct length, so savings come from failure tails.}
\label{fig:tail}
\vspace{-7pt}
\end{figure}

\vspace{4.5pt}\noindent\textbf{Savings come from failure tails without surrender collapse.}
Decomposing lengths in Figure~\ref{fig:tail} pinpoints \CAPS{}'s extra efficiency. Whereas \DDCA{} matches \CAPS{} on \emph{correct} solutions at 1,900 vs.\ 1,984 tokens on 1.5B and 2,022 vs.\ 2,009 on 7B, \CAPS{} cuts \emph{wrong}-answer length from 7,365 to \textbf{5,367} on 1.5B and 5,707 to \textbf{4,864} on 7B. This slashes avg4 16k truncation from 9.7\% to \textbf{3.4\%} on 1.5B and 2.7\% to \textbf{1.3\%} on 7B, and cuts 1.5B Minerva and OlympiadBench truncation to \textbf{0.4\%} and \textbf{4.0\%} vs.\ \textbf{17.7\%} and \textbf{20.4\%} for \DDCA{}. Across three seeds in \cref{tab:multiseed} and \cref{fig:app-seeds-tail}, \CAPS{} saves 384 tokens on 1.5B, cuts token std 64\%, removes \DDCA{}'s 20.1\% spike to cut competition truncation to \textbf{7.1\% vs.\ 13.6\%} with $+1.1$ pts avg4 acc., and on 7B saves 447 total and 1,177 failure tokens at \textbf{3.3\% vs.\ 5.5\%} truncation. Short wrong guesses settle at 14.9\% in Figure~\ref{fig:hero}(a), matching \DDCA{} after a 22.7\% peak and avoiding 71--78\% collapse. In Figure~\ref{fig:budget}(c), \CAPS{} wins AES on all 12 pairs, opening $+0.70$ on 1.5B AIME25 where all baselines turn negative and $+0.18$ on 7B AIME25. On 2025 AIME~I Problem~12 in \cref{app:examples}, Base and \DDCA{} loop to 16k at 0/16 and \TLMRE{} quits in 548 tokens at 0/16, while \CAPS{} solves \textbf{16/16} with a 7.2k-token rollout.

\subsection{Component Ablations}
\label{sec:ablations}

\begin{table}[t]
\centering
\caption{\textbf{Component ablations of \CAPS{}} on 1.5B at step~300 over avg4, reporting converged runs with collapse rates in the text.}
\label{tab:ablations}
\vspace{2pt}
\resizebox{\columnwidth}{!}{%
\setlength{\tabcolsep}{2.8pt}
\renewcommand{\arraystretch}{1.18}
\scriptsize
\begin{tabular}{@{}l ccccc ccc@{}}
\toprule
\textbf{Variant} & \textbf{Cap} & \textbf{Sum} & \textbf{Shrink} & \textbf{KL} & \textbf{Dual} & \textbf{Acc} & \textbf{\#Tok} & \textbf{AES} \\
\midrule
\rowcolor{capsfill}
\textbf{\CAPS{} (Full)} & \cmark & \cmark & \cmark & \cmark & \cmark & \textbf{67.4} & 3,357 & \textbf{0.67} \\
w/o cap & \xmark & \cmark & \cmark & \cmark & \cmark & 65.5 & 3,091 & 0.62 \\
$k{=}0$ sub-prob. & \cmark & \xmark & \cmark & \cmark & \cmark & 66.1 & 3,260 & 0.62 \\
Freeze failures & \cmark & \cmark & \xmark & \cmark & \cmark & 66.4 & 3,423 & 0.61 \\
Linearized hinge & \cmark & \cmark & \cmark & \xmark & \cmark & 64.7 & \textbf{3,057} & 0.59 \\
Fixed price & \cmark & \cmark & \cmark & \cmark & \xmark & 66.5 & 3,345 & 0.63 \\
\bottomrule
\end{tabular}%
}
\vspace{2pt}
\parbox{\columnwidth}{\tiny \textbf{Cap:} $q_i\!\le\!a_i$ on $\Wset$. \textbf{Sum:} $\sum q_i\!=\!1$. \textbf{Shrink:} bill failures. \textbf{KL:} projection. \textbf{Dual:} online $\tilde{\lambda}_t$.}
\vspace{-5pt}
\end{table}

Table~\ref{tab:ablations} disables one component at a time on 1.5B avg4, and full \CAPS{} leads accuracy and AES even among converged runs. Removing the failure cap costs \textbf{1.9 pts} on its converged run while collapsing 1/3 seeds to 47.5\% and 8,384 tokens. Dropping conservation via sub-probabilities $q_i = a_i e^{-\tilde{\lambda}(\ell_i - \min \ell)}$ loses 1.3 pts on its surviving run and \textbf{collapses 2/3 seeds into fast failure} at 17.9\% and 16.9\% acc.\ with 83\% and 86\% short wrong guesses, consistent with non-conserving backflow in Lemma~\ref{lem:target}.

Freezing failures at $q_i = a_i$ leaves failure tails unpriced, dropping 1.0 pt, adding tokens, lowering AES to 0.61, and collapsing 2/3 seeds. Replacing the KL projection with its linearized hinge from Proposition~\ref{prop:linear} drops \textbf{2.7 pts} on its converged run, while 1/3 seeds blows up to 6,113 tokens at 61.4\% acc. Fixing $\lambda=0.4853/L_0$, the post-hoc mean dual price across six healthy 1.5B runs unavailable before training, matches length at 3,345 tokens yet drops 0.9 pts and lowers AES to 0.63.

\subsection{Online Dynamics and Exploration Ceiling}
\label{sec:dual-dynamics}

\begin{figure}[t]
\centering
\includegraphics[width=0.98\columnwidth]{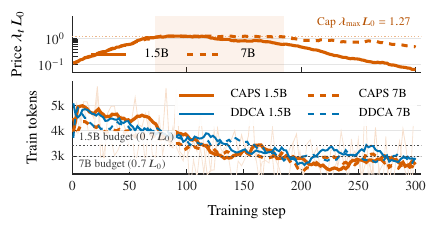}
\vspace{-10pt}
\caption{\textbf{Budget controller dynamics.} \emph{Top:} Log-scale price $\lambda_t L_0$ with cap shaded. \emph{Bottom:} Length vs.\ $B=0.7 L_0$ and \DDCA{}, spikes clipped.}
\label{fig:dual}
\vspace{-9pt}
\end{figure}

Figure~\ref{fig:dual} traces the dual's \emph{ramp-then-release} profile. Above $B = 0.7 L_0$, $\lambda_t L_0$ climbs from 0.1145 to its cap of 1.272 by steps~83 and~78, then unwinds to 0.065 and 0.476. Over the final 50 steps, \CAPS{} stays within budget at $0.82B$ and $0.91B$ with comparable accuracy and healthy entropy in \cref{fig:app-dynamics}. Under the 8k training cap, which clips \DDCA{}'s loops, lengths look similar, yet at 16k test time \DDCA{}'s tail resurfaces at 4,335 vs.\ 3,407 tokens, echoing Diagnosis~III. Because the controller relaxes once in budget, compression preserves pass@16. In Table~\ref{tab:passk-main}, \CAPS{} wins 1.5B AMC23 pass@16 at \textbf{97.5\%} and leads all RL baselines on 3-suite mean pass@16 at \textbf{73.6\%} vs.\ 65.3--71.7\%, beating LACONIC by 8.3 pts and staying within 0.6 pts of $2\times$-longer Base, while 7B matches or exceeds Base in \cref{tab:passk}. Sweeping $\rho \in \{0.60, 0.70, 0.85\}$ in \cref{tab:rho-sweep} further confirms monotonic length control from 3,011 to 3,857 tokens with peak accuracy and AES at $\rho = 0.70$.

\section{Related Work}
\label{sec:related}

\noindent\textbf{Group-relative RLVR.}
GRPO \citep{shao2024deepseekmath} and RLOO \citep{kool2019buy4,ahmadian2024rloo} anchor modern reasoning post-training \citep{guo2025deepseekr1,kimi2025k15}. Recent work diagnoses estimator biases in Dr.~GRPO \citep{liu2025drgrpo}, overlong shaping in DAPO \citep{yu2025dapo}, entropy collapse \citep{cui2025entropy}, and all-fail std-cancellation \citep{wang2026darkroom}. Diagnosis~II quantifies this price cancellation across length-shaping sweeps, and \CAPS{} plugs directly into any RLVR trainer.

\vspace{3pt}\noindent\textbf{Length shaping for efficient reasoning.}
Efficiency work \citep{chen2025overthinking,sui2025survey,wu2026art} splits by which rollouts are priced. \emph{Charge-all methods} such as linear penalties, A-DLP/\TLMRE{} \citep{su2025tlmre}, O1-Pruner \citep{luo2025o1pruner}, ALP \citep{xiang2025alp}, GRPO-$\lambda$ \citep{dai2025grpolambda}, CARE \citep{he2026care}, and Kimi~k1.5 \citep{kimi2025k15} risk reinforcing short failures \citep{yu2026phantom,li2026gr3,nohara2026optimal}, whereas we lift the failure cap from rewards to advantages. \emph{Correct-only methods} including \citet{arora2025efficient}, \DDCA{} \citep{peng2026ddca}, DRPO \citep{li2026drpo}, Short-RL \citep{yuan2026shortrl}, ACOER \citep{lee2026acoer}, and ICR \citep{wang2026icr} omit failure penalties, freezing $q_i=a_i$ at the advantage level in \DDCA{} and DRPO, which \CAPS{} generalizes via $q_i\le a_i$. \emph{Truncation and target methods} including ThinkPrune \citep{hou2025thinkprune}, L1 \citep{aggarwal2025l1}, ShorterBetter \citep{yi2025shorterbetter}, LASER \citep{liu2026laser}, AdaptThink \citep{zhang2025adaptthink}, DLER \citep{liu2025dler}, and LEAD \citep{wei2026lead} use cutoffs or targets.

\begin{table}[t]
\centering
\caption{\textbf{Competition pass@$K$ on 1.5B} over 16 samples per problem, with $^\dagger$ marking early-stopped checkpoints, \textbf{bold} best, and \underline{underline} second. \CAPS{} leads all RL baselines on mean pass@16 at 53\% fewer six-benchmark tokens.}
\label{tab:passk-main}
\vspace{1pt}
\resizebox{\columnwidth}{!}{%
\setlength{\tabcolsep}{2.2pt}
\renewcommand{\arraystretch}{0.99}
\scriptsize
\begin{tabular}{@{}l ccc ccc ccc c@{}}
\toprule
\multirow{2}{*}{\textbf{Method}} & \multicolumn{3}{c}{\textbf{AMC23}} & \multicolumn{3}{c}{\textbf{AIME25}} & \multicolumn{3}{c}{\textbf{AIME24}} & \textbf{Avg} \\
\cmidrule(lr){2-4}\cmidrule(lr){5-7}\cmidrule(lr){8-10}\cmidrule(lr){11-11}
& @1 & @4 & @16 & @1 & @4 & @16 & @1 & @4 & @16 & @16 \\
\midrule
Base & 66.1 & 85.4 & 92.5 & \underline{23.8} & \textbf{36.4} & \textbf{50.0} & 29.6 & 53.8 & \textbf{80.0} & \textbf{74.2} \\
\addlinespace[1pt]\hdashline[2pt/2pt]\addlinespace[1.5pt]
\RLOO{} & 69.7 & 88.7 & 92.5 & 22.1 & 32.3 & 40.0 & 27.9 & 48.5 & 63.3 & 65.3 \\
GRPO+LP$^\dagger$ & 72.5 & \textbf{91.2} & \underline{95.0} & 22.1 & 35.4 & \underline{46.7} & 29.6 & 54.6 & 73.3 & 71.7 \\
ThinkPrune-4k & \underline{73.1} & \underline{91.1} & \underline{95.0} & 22.9 & 33.8 & 43.3 & \textbf{30.2} & \textbf{57.3} & \underline{76.7} & 71.7 \\
\TLMRE{}$^\dagger$ & 69.2 & 85.1 & \underline{95.0} & 20.8 & 33.3 & 40.0 & \textbf{30.2} & \underline{55.8} & 73.3 & 69.4 \\
LACONIC & 69.2 & 86.2 & 92.5 & 19.6 & 33.6 & 43.3 & 24.2 & 43.0 & 60.0 & 65.3 \\
\DDCA{} & 72.2 & 89.0 & \underline{95.0} & 22.3 & \underline{35.5} & 43.3 & \underline{29.8} & 50.9 & \underline{76.7} & 71.7 \\
\rowcolor{capsfill}
\textbf{\CAPS{} (Ours)} & \textbf{73.8} & \underline{91.1} & \textbf{97.5} & \textbf{25.8} & 35.4 & \underline{46.7} & \textbf{30.2} & 51.4 & \underline{76.7} & \underline{73.6} \\
\bottomrule
\end{tabular}%
}
\vspace{-5pt}
\end{table}

\vspace{3pt}\noindent\textbf{Lagrangian budgeting and KL-projection RL.}
CMDP dual control \citep{altman1999cmdp,tessler2019rcpo,stooke2020pid} pairs with excess or clipped penalties in LACONIC \citep{liu2026laconic}, Leash \citep{li2026leash}, PALU \citep{gao2025palu}, and DUET \citep{hu2026duet}. \CAPS{} ensures advantage-level safety via capped I-projections \citep{csiszar1975iprojection} and KL-projection RL \citep{peters2010reps,abdolmaleki2018mpo,song2020vmpo,peng2019awr,qu2026lpo}.

\section{Conclusion and Outlook}
\label{sec:conclusion}

The key question in length-shaped RLVR is not \emph{how hard} to penalize long reasoning, but \emph{where target probability mass flows}. Enforcing one rule, that \emph{probability may leave a failure, never enter one}, inside a minimum-KL projection yields \CAPS{}, an analytic, bounded, zero-sum operator with advantage-level safety at every price. Paired with a scale-invariant budget controller under 0.1\% overhead, \CAPS{} cuts tokens 53\% on 1.5B and 7B, leads 1.5B accuracy while matching 7B Base, slashes failure tails, and wins AES on all six benchmarks. Our current evaluation focuses on two distilled Qwen math models under exact verifiers. Because capped projection is cost-agnostic, extending it to broader model families, non-math domains, noisy verifiers, and tool or latency budgets is a natural next step.

\clearpage
\bibliography{references}
\bibliographystyle{icml2027}

\newpage
\appendix
\onecolumn
\raggedbottom
\renewcommand{\topfraction}{0.88}
\renewcommand{\bottomfraction}{0.88}
\renewcommand{\textfraction}{0.10}
\renewcommand{\floatpagefraction}{0.80}
\setcounter{totalnumber}{5}

\section{Mathematical Proofs}
\label{app:proofs}

\subsection{Proof of Proposition~\ref{prop:closed} (Closed-Form Solution)}
\label{app:prop1}

\begin{proof}
Throughout Appendix~\ref{app:proofs}, $\ell_i = L_i / L_0$ and $\tilde{\lambda} = \lambda L_0 \ge 0$ ($\tilde{\lambda}\ell_i = \lambda L_i$). Let $\mathcal{F} = \{q \in \Delta_G : q_i \le a_i,\; \forall\,i \in \Wset\}$ denote the feasible set of Problem~\eqref{eq:caps-opt}, where $a_i = 1/G > 0$ for all $i \in \{1,\dots,G\}$. Because $\mathcal{F}$ is non-empty ($a \in \mathcal{F}$), compact, and convex, and the objective
\[
J(q) = \sum_{i=1}^G q_i \log\frac{q_i}{a_i} + \tilde{\lambda} \sum_{i=1}^G q_i \ell_i
\]
is strictly convex on $\Delta_G$, Problem~\eqref{eq:caps-opt} admits a unique minimizer $q^\lambda \in \mathcal{F}$.

\paragraph{Case 1: $k = |\Cset| = 0$.}
Every index lies in $\Wset$, so any $q \in \mathcal{F}$ satisfies $q_i \le a_i$ for all $i$ alongside $\sum_{i=1}^G q_i = 1 = \sum_{i=1}^G a_i$. This forces $q_i = a_i$ for all $i$; hence $\mathcal{F} = \{a\}$, $q^\lambda = a$, and $A^{\mathrm{len}} \equiv \mathbf{0}$.

\paragraph{Case 2: $k \ge 1$ and $\lambda = 0$ ($\tilde{\lambda} = 0$).}
Minimizing $\KL(q \,\|\, a)$ over $\mathcal{F} \ni a$ uniquely yields $q^0 = a$ and $A^{\mathrm{len}} \equiv \mathbf{0}$.

\paragraph{Case 3: $k \ge 1$ and $\lambda > 0$ ($\tilde{\lambda} > 0$).}
Since $a_i > 0$ and $\lim_{u \downarrow 0} \frac{d}{du}(u\log(u/a_i)) = -\infty$, the unique minimizer satisfies $q_i^\lambda > 0$ for all $i$, so the non-negativity constraints $q_i \ge 0$ are strictly inactive. Introduce Lagrange multipliers $\mu \in \R$ for $\sum_{i=1}^G q_i = 1$ and $\nu_i \ge 0$ for $q_i - a_i \le 0$ ($i \in \Wset$), setting $\nu_i = 0$ for $i \in \Cset$:
\[
\mathcal{L}(q, \mu, \nu) = \sum_{i=1}^G q_i \log\frac{q_i}{a_i} + \tilde{\lambda} \sum_{i=1}^G q_i \ell_i + \mu\!\left(\sum_{i=1}^G q_i - 1\right) + \sum_{i \in \Wset} \nu_i (q_i - a_i).
\]
Stationarity $\frac{\partial \mathcal{L}}{\partial q_i} = \log(q_i / a_i) + 1 + \tilde{\lambda} \ell_i + \mu + \nu_i = 0$ yields
\[
\frac{q_i}{a_i} = \exp\!\big(-(\tilde{\lambda} \ell_i + 1 + \mu + \nu_i)\big).
\]
Define the break-even length $h := -(1 + \mu)/\tilde{\lambda} \in \R$.
\begin{itemize}
\item For $i \in \Cset$, $\nu_i = 0$, giving $q_i / a_i = \exp(-\tilde{\lambda}(\ell_i - h))$.
\item For $i \in \Wset$, complementary slackness requires $\nu_i \ge 0$, $q_i \le a_i$, and $\nu_i(q_i - a_i) = 0$:
  \begin{itemize}
  \item If $\ell_i > h$, setting $\nu_i = 0$ gives $q_i / a_i = \exp(-\tilde{\lambda}(\ell_i - h)) < 1$, which is strictly feasible and complementary. Conversely, $\nu_i > 0$ would yield $q_i / a_i = e^{-\tilde{\lambda}(\ell_i - h) - \nu_i} < 1$, contradicting complementary slackness.
  \item If $\ell_i \le h$, $\nu_i = 0$ would produce $q_i / a_i = e^{\tilde{\lambda}(h - \ell_i)} \ge 1$; primal feasibility $q_i \le a_i$ forces $q_i = a_i$ with dual multiplier $\nu_i = \tilde{\lambda}(h - \ell_i) \ge 0$, satisfying complementary slackness.
  \end{itemize}
  Combining both subcases yields $q_i / a_i = \exp(-\tilde{\lambda}(\ell_i - h)_+)$.
\end{itemize}
Because Problem~\eqref{eq:caps-opt} is convex with linear constraints, the KKT conditions are necessary and sufficient. To verify that normalization $F(h) = 1$ uniquely determines $h$, write
\[
F(h) = \sum_{i \in \Cset} a_i \exp\!\big(-\tilde{\lambda}(\ell_i - h)\big) + \sum_{i \in \Wset} a_i \exp\!\big(-\tilde{\lambda}(\ell_i - h)_+\big).
\]
Since $k \ge 1$ and $\tilde{\lambda} > 0$, the first sum is continuous and strictly increasing with $\lim_{h \to -\infty} F(h) = 0$ and $\lim_{h \to +\infty} F(h) = +\infty$, while every term in the second sum is continuous and non-decreasing. By the intermediate value theorem, $F(h) = 1$ admits a unique root $h = h(\lambda)$.

Finally, let $\ell_{\min}^{\Cset} = \min_{i \in \Cset} \ell_i$. If $h < \ell_{\min}^{\Cset}$, then every $i \in \Cset$ has $\exp(-\tilde{\lambda}(\ell_i - h)) < 1$ and every $i \in \Wset$ has $\exp(-\tilde{\lambda}(\ell_i - h)_+) \le 1$, giving $F(h) < \sum_{i=1}^G a_i = 1$, a contradiction. Therefore $h(\lambda) \ge \min_{i \in \Cset} \ell_i$. By the symmetric argument, $h(\lambda) \le \max_{1 \le i \le G} \ell_i$.
\end{proof}

\subsection{Proof of Proposition~\ref{prop:guarantees} (Price-Independent Guarantees)}
\label{app:prop2}

\begin{proof}
Fix any group and $\lambda \ge 0$. If $k = 0$ or $\lambda = 0$, $q^\lambda = a$ and $A^{\mathrm{len}} \equiv \mathbf{0}$, so (i)--(iv) hold trivially. Assume $k \ge 1$ and $\tilde{\lambda} > 0$.

\textbf{(i) Zero-sum and universal bounds.}
Since $q^\lambda \in \Delta_G$ with strictly positive coordinates $0 < q_i^\lambda \le 1$ and $a_i = 1/G$, we have $\sum_{i=1}^G A_i^{\mathrm{len}} = \sum_{i=1}^G (G q_i^\lambda - 1) = G\sum_{i=1}^G q_i^\lambda - G = 0$ and $-1 < G q_i^\lambda - 1 = A_i^{\mathrm{len}} \le G - 1$, independent of $\lambda$ and $\{\ell_i\}$.

\textbf{(ii) One-way probability flow.}
For $i \in \Wset$, $\tilde{\lambda}(\ell_i - h)_+ \ge 0$, so $q_i^\lambda / a_i = \exp(-\tilde{\lambda}(\ell_i - h)_+) \le 1$ and hence $A_i^{\mathrm{len}} \le 0$, with equality iff $\ell_i \le h(\lambda)$. Because $u \mapsto \exp(-\tilde{\lambda}(u - h)_+) - 1$ is non-increasing, $A_i^{\mathrm{len}}$ is monotone non-increasing in $\ell_i$ on $\Wset$. By zero-sum (i), $\sum_{i \in \Cset} A_i^{\mathrm{len}} = -\sum_{i \in \Wset} A_i^{\mathrm{len}} \ge 0$. For any shortest correct response $i^* \in \arg\min_{i \in \Cset} \ell_i$, Proposition~\ref{prop:closed} gives $h(\lambda) \ge \ell_{i^*}$, so $A_{i^*}^{\mathrm{len}} = \exp(\tilde{\lambda}(h(\lambda) - \ell_{i^*})) - 1 \ge 0$. When $k = 1$, the lone correct response is $i^*$ and receives $A_{i^*}^{\mathrm{len}} = -\sum_{j \in \Wset} A_j^{\mathrm{len}} \ge 0$, strictly positive whenever any failure exceeds $h(\lambda)$.

\textbf{(iii) Exact Jeffreys shortening identity.}
Partition $\Wset$ into capped failures $\Wset_{\mathrm{cap}} = \{i \in \Wset : \ell_i \le h\}$ and uncapped failures $\Wset_{\mathrm{free}} = \{i \in \Wset : \ell_i > h\}$. For every $i \in \Wset_{\mathrm{cap}}$, $q_i^\lambda = a_i$, so both $(q_i^\lambda - a_i)\log(q_i^\lambda / a_i) = 0$ and $(q_i^\lambda - a_i)(-\tilde{\lambda}(\ell_i - h)) = 0$. For every $i \in \Cset \cup \Wset_{\mathrm{free}}$, Eq.~\eqref{eq:caps-closed} yields $\log(q_i^\lambda / a_i) = -\tilde{\lambda}(\ell_i - h)$. Summing over all $i$:
\begin{align*}
\KL(q^\lambda \,\|\, a) + \KL(a \,\|\, q^\lambda)
&= \sum_{i=1}^G (q_i^\lambda - a_i)\log\frac{q_i^\lambda}{a_i}
= \sum_{i \in \Cset \cup \Wset_{\mathrm{free}}} (q_i^\lambda - a_i)\big(-\tilde{\lambda}(\ell_i - h)\big) \\
&= -\tilde{\lambda} \sum_{i=1}^G (q_i^\lambda - a_i)\ell_i + \tilde{\lambda} h \sum_{i=1}^G (q_i^\lambda - a_i)
= \tilde{\lambda}\big(\E_a[\ell] - \E_{q^\lambda}[\ell]\big),
\end{align*}
where the last equality uses $\sum_{i=1}^G (q_i^\lambda - a_i) = 0$.
Since KL divergence is non-negative and vanishes iff both distributions coincide, $\E_a[\ell] - \E_{q^\lambda}[\ell] \ge 0$ with equality iff $q^\lambda = a$. Furthermore, the value function $g(\tilde{\lambda}) := \min_{q \in \mathcal{F}}\{\KL(q\,\|\,a) + \tilde{\lambda} \E_q[\ell]\}$ is the pointwise infimum of affine functions of $\tilde{\lambda}$ and therefore concave on $[0, \infty)$. Since $q^\lambda$ is unique, Danskin's theorem gives $g'(\tilde{\lambda}) = \E_{q^\lambda}[\ell]$, which is continuous and non-increasing in $\tilde{\lambda}$ (and hence in $\lambda = \tilde{\lambda}/L_0$); thus $\E_a[\ell] - \E_{q^\lambda}[\ell]$ is continuous and non-decreasing in $\lambda$.

\textbf{(iv) Clean endpoints.}
For $k = 0$, $q^\lambda = a$ identically for all $\lambda \ge 0$. Assume $k \ge 1$. As $\lambda \to 0$ ($\tilde{\lambda} \to 0$), $h(\lambda) \in [\min_{\Cset}\ell, \max_i \ell]$ stays bounded, so $\tilde{\lambda}(\ell_i - h(\lambda)) \to 0$ and $A^{\mathrm{len}} \to \mathbf{0}$. As $\lambda \to \infty$ ($\tilde{\lambda} \to \infty$), let $\ell^* = \min_{i \in \Cset} \ell_i$ and $\Cset^* = \{i \in \Cset : \ell_i = \ell^*\}$. For $i \in \Cset^*$, $q_i^\lambda = \frac{1}{G} e^{\tilde{\lambda}(h(\lambda) - \ell^*)} \le 1$ gives $h(\lambda) \le \ell^* + \frac{\log G}{\tilde{\lambda}}$, which combined with $h(\lambda) \ge \ell^*$ forces $\lim_{\lambda \to \infty} h(\lambda) = \ell^*$. Therefore: (a)~every rollout with $\ell_i > \ell^*$ satisfies $q_i^\lambda \to 0$; (b)~every failure with $\ell_i \le \ell^*$ stays frozen at $q_i^\lambda = a_i$; and (c)~by conservation and symmetry, all remaining mass $1 - \frac{1}{G}|\{i \in \Wset : \ell_i \le \ell^*\}|$ concentrates uniformly on $\Cset^*$.
\end{proof}

\subsection{Proof of Proposition~\ref{prop:min-int} (Minimum-Intervention Optimality)}
\label{app:prop3}

\begin{proof}
Let $\mathcal{F} = \{q \in \Delta_G : q_i \le a_i,\; \forall\,i \in \Wset\}$ and $m_{\min} = \min_{q \in \mathcal{F}} \E_q[\ell]$. Fix $m \in (m_{\min}, \E_a[\ell]]$ and consider
\begin{equation}
\min_{q \in \mathcal{F}} \; \KL(q \,\|\, a) \qquad \text{s.t.}\qquad \E_q[\ell] \le m.
\label{eq:primal-min-int}
\end{equation}
If $m = \E_a[\ell]$, $q = a = q^0$ is feasible and globally minimizes $\KL(q\,\|\,a)$, so $\lambda = 0$ suffices. If $m \in (m_{\min}, \E_a[\ell])$, choose $q^{\min} \in \mathcal{F}$ with $\E_{q^{\min}}[\ell] = m_{\min} < m$. Then for any $\varepsilon \in \big(0,\, \frac{m - m_{\min}}{\E_a[\ell] - m_{\min}}\big)$, the convex combination $q_\varepsilon := (1-\varepsilon)q^{\min} + \varepsilon a \in \mathcal{F}$ has strictly positive coordinates ($q_\varepsilon \in \mathbb{R}_{>0}^G = \mathrm{relint}(\mathrm{dom}\,\KL(\cdot\|a))$) and strictly satisfies $\E_{q_\varepsilon}[\ell] < m$. Since all constraints defining $\mathcal{F}$ and $\E_q[\ell] \le m$ are affine, $q_\varepsilon$ verifies the refined Slater condition for affine inequalities. By strong convex duality, there exists a Lagrange multiplier $\tilde{\lambda} \ge 0$ (corresponding to per-token price $\lambda = \tilde{\lambda}/L_0 \ge 0$) such that any minimizer $q^*$ of~\eqref{eq:primal-min-int} minimizes the partial Lagrangian $\KL(q\,\|\,a) + \tilde{\lambda}(\E_q[\ell] - m)$ over $\mathcal{F}$. Dropping the constant $-\tilde{\lambda} m$ recovers Problem~\eqref{eq:caps-opt}, whose unique solution is $q^\lambda$; hence $q^* = q^\lambda$.
\end{proof}

\subsection{Proof of Proposition~\ref{prop:linear} (Small-Price Limit = Balanced Hinge)}
\label{app:prop4}

\begin{proof}
If $k = 0$, both $A^{\mathrm{len}}$ and $v$ vanish identically. Assume $k \ge 1$ and define
\[
\Phi(h) := \sum_{i \in \Cset} (h - \ell_i) - \sum_{i \in \Wset} (\ell_i - h)_+.
\]
Because $k \ge 1$, $\Phi$ is continuous, piecewise linear, and strictly increasing with one-sided slopes $\Phi'_+(h), \Phi'_-(h) \ge k$ everywhere and $\lim_{h \to \pm\infty}\Phi(h) = \pm\infty$. Hence $\Phi(h_0) = 0$ has a unique root $h_0 \in [\min_{\Cset}\ell, \max_i \ell]$, and the vector $v_i = h_0 - \ell_i$ ($i \in \Cset$), $v_i = -(\ell_i - h_0)_+$ ($i \in \Wset$) satisfies $\sum_{i=1}^G v_i = \Phi(h_0) = 0$.

Uniformly over $h \in [\min_{\Cset}\ell, \max_i \ell]$ and $\tilde{\lambda} \in (0, 1]$, Taylor expansion $e^u = 1 + u + O(u^2)$ gives
\[
G\big(F(h) - 1\big) = \sum_{i \in \Cset}\big(e^{\tilde{\lambda}(h - \ell_i)} - 1\big) + \sum_{i \in \Wset}\big(e^{-\tilde{\lambda}(\ell_i - h)_+} - 1\big) = \tilde{\lambda}\,\Phi(h) + O(\tilde{\lambda}^2).
\]
Evaluating at $h = h(\lambda)$ where $F(h(\lambda)) = 1$ implies $|\Phi(h(\lambda))| = O(\tilde{\lambda})$. Since $|\Phi(h) - \Phi(h_0)| \ge k|h - h_0|$, we obtain $|h(\lambda) - h_0| \le \frac{1}{k}|\Phi(h(\lambda))| = O(\tilde{\lambda})$. Substituting $h(\lambda) = h_0 + O(\tilde{\lambda})$ into Eq.~\eqref{eq:caps-closed}:
\begin{itemize}
\item For $i \in \Cset$: $\tilde{\lambda}(h(\lambda) - \ell_i) = \tilde{\lambda}(h_0 - \ell_i) + O(\tilde{\lambda}^2)$, whence $A_i^{\mathrm{len}} = \tilde{\lambda}(h_0 - \ell_i) + O(\tilde{\lambda}^2) = \tilde{\lambda} v_i + O(\tilde{\lambda}^2)$.
\item For $i \in \Wset$: since $u \mapsto (u)_+$ is 1-Lipschitz, $|(\ell_i - h(\lambda))_+ - (\ell_i - h_0)_+| \le |h(\lambda) - h_0| = O(\tilde{\lambda})$ even at the hinge $\ell_i = h_0$. Thus $\tilde{\lambda}(\ell_i - h(\lambda))_+ = \tilde{\lambda}(\ell_i - h_0)_+ + O(\tilde{\lambda}^2)$, giving $A_i^{\mathrm{len}} = -\tilde{\lambda}(\ell_i - h_0)_+ + O(\tilde{\lambda}^2) = \tilde{\lambda} v_i + O(\tilde{\lambda}^2)$.
\end{itemize}
This completes the proof.
\end{proof}

\subsection{Proof of Lemma~\ref{lem:target} and Softmax Backflow under Non-Conserving Targets}
\label{app:lemma1}

\begin{proof}[Proof of Lemma~\ref{lem:target}]
Since $a_i = 1/G$ and $q_i = a_i(1 + w_i)$, $w_i \ge -1$ yields $q_i \ge 0$ and $\sum_{i=1}^G w_i = 0$ gives $\sum_{i=1}^G q_i = 1$, so $q \in \Delta_G$. Holding $q$ (equivalently $w$) fixed under stop-gradient and using $q_i - a_i = \frac{1}{G} w_i$,
\[
\frac{1}{G}\sum_{i=1}^G w_i \nabla_\theta \log \pi_\theta(y_i \mid x)
= \sum_{i=1}^G (q_i - a_i)\nabla_\theta \log \pi_\theta(y_i \mid x)
= \nabla_\theta\!\left[\sum_{i=1}^G q_i \log \pi_\theta(y_i \mid x) - \sum_{i=1}^G a_i \log \pi_\theta(y_i \mid x)\right]\!.
\]
Conversely, any $q \in \Delta_G$ defines $w_i = G q_i - 1 \ge -1$ with $\sum_{i=1}^G w_i = 0$.
\end{proof}

\vspace{4pt}\noindent\textbf{Implicit probability backflow under non-conserving targets (two-response counterexample).}
Suppose an all-wrong group ($k=0$) receives a non-conserving sub-probability target $q_i = a_i e^{-\tilde{\lambda}(\ell_i - \min_j \ell_j)} \le a_i$ (our ``$k{=}0$ sub-prob.'' ablation in \S\ref{sec:ablations}), producing non-positive advantages $w_i \le 0$ with $\sum_i w_i < 0$. Even though no failure receives a positive advantage, the softmax normalization of $\pi_\theta$ still increases the probability of the shortest failure.

Concretely, consider a two-response softmax policy $\pi_\theta(y_i) = \frac{e^{z_i}}{e^{z_1} + e^{z_2}}$ over a short failure $y_1$ and a long failure $y_2$ at $z_1 = z_2$ ($\pi(y_1) = \pi(y_2) = \frac{1}{2}$). Assign $w_1 = 0$ and $w_2 = -\delta < 0$. Since $\nabla_z \log \pi_\theta(y_2) = (-\frac{1}{2}, +\frac{1}{2})$, the policy gradient is
\[
g = \frac{1}{2}\big(w_1 \nabla_z \log \pi_\theta(y_1) + w_2 \nabla_z \log \pi_\theta(y_2)\big) = \left(+\frac{\delta}{4},\; -\frac{\delta}{4}\right).
\]
A gradient-ascent step $z \leftarrow z + \alpha g$ raises $z_1$ by $+\alpha\delta/4$ and strictly increases $\pi_\theta(y_1)$, matching a positive bonus $+\delta/2$ on $y_1$ and $-\delta/2$ on $y_2$. In general independent softmax policies, $g_j = \frac{1}{G}(w_j - p_j \sum_i w_i)$ adds a positive shift $-p_j\sum_i w_i/G > 0$ when $\sum_i w_i < 0$, which can raise lightly penalized failures (mirrored by 2/3 collapsed seeds in \S\ref{sec:ablations}); conserving $\sum_i w_i=0$ removes this non-conserving shift, while actual multi-step updates also depend on $\pi_\theta$ and $A^{\mathrm{acc}}$.

\vspace{4pt}
\section{Implementation, Overhead, and Supplementary Diagnostics}
\label{app:impl}

\paragraph{Numerical stability, 1D bisection, and drop-in code.}
Given a prompt group with $k = |\Cset| \ge 1$, normalized lengths $\ell_i = L_i / L_0$, and dimensionless price $\tilde{\lambda} = \lambda L_0 \ge 0$ (so $\lambda L_i = \tilde{\lambda} \ell_i$), the break-even threshold $h(\lambda)$ solving $F(h) = 1$ in Eq.~\eqref{eq:caps-closed} is bracketed tightly inside $[h_{\mathrm{lo}}, h_{\mathrm{hi}}] = [\min_{i \in \Cset} \ell_i,\; \max_{1 \le i \le G} \ell_i]$ (returning $A^{\mathrm{len}} = \mathbf{0}$ if $h_{\mathrm{lo}} = h_{\mathrm{hi}}$). Shifting all lengths by $\min_j \ell_j$ leaves $A^{\mathrm{len}}$ invariant; under our upper price bound $\tilde{\lambda}_{\max} = 1.272$ and $\max_j \ell_j < 2.0$, the exponent never exceeds $2.6$ (evaluating $\log F(h) = 0$ via \texttt{logsumexp} handles arbitrary unbounded $\tilde{\lambda}$). Fifty bisection iterations shrink the bracket by $2^{-50} < 10^{-15}$, reducing $|\sum_{i=1}^G A_i^{\mathrm{len}}|$ to $\sim\!10^{-14}$ on typical rollout scales. Below is the 14-line single-group PyTorch reference operator:

\vspace{1pt}
{\setlength{\fboxsep}{4pt}\noindent\fcolorbox{black!18}{softgray}{%
\begin{minipage}{\dimexpr\linewidth-2\fboxsep-2\fboxrule\relax}
\fontsize{7.7}{8.9}\selectfont\ttfamily
\textcolor{mutedgray}{\# Inputs: c (bool[G], correctness), L (float[G], token lengths), lam\_tilde = lambda * L0}\\
\textbf{def} caps\_length\_advantage(c, L, lam\_tilde, L0, n\_iter=50):\\
\hspace*{1.4em}L = L.double() \hspace*{1.0em}\textcolor{mutedgray}{\# float64 for <1e-14 zero-sum accuracy}\\
\hspace*{1.4em}\textbf{if} c.sum() == 0 \textbf{or} lam\_tilde <= 0: \textbf{return} torch.zeros\_like(L)\\
\hspace*{1.4em}ell = (L - L.min()) / L0 \hspace*{1.0em}\textcolor{mutedgray}{\# shift-invariant normalized length}\\
\hspace*{1.4em}lo, hi = ell[c].min(), ell.max()\\
\hspace*{1.4em}\textbf{if} hi - lo < 1e-12: \textbf{return} torch.zeros\_like(L)\\
\hspace*{1.4em}\textbf{for} \_ \textbf{in} range(n\_iter):\\
\hspace*{2.8em}mid = 0.5 * (lo + hi)\\
\hspace*{2.8em}exp\_c = torch.exp(-lam\_tilde * (ell[c] - mid))\\
\hspace*{2.8em}exp\_w = torch.exp(-lam\_tilde * torch.clamp(ell[\~{}c] - mid, min=0.0))\\
\hspace*{2.8em}F = (exp\_c.sum() + exp\_w.sum()) / len(L)\\
\hspace*{2.8em}lo, hi = (mid, hi) \textbf{if} F < 1.0 \textbf{else} (lo, mid)\\
\hspace*{1.4em}h = 0.5 * (lo + hi);\, delta = torch.where(c, ell - h, torch.clamp(ell - h, min=0.0))\\
\hspace*{1.4em}\textbf{return} torch.exp(-lam\_tilde * delta) - 1.0 \hspace*{0.8em}\textcolor{mutedgray}{\# zero-sum, in (-1, G-1], <= 0 on failures}
\end{minipage}}}
\vspace{3pt}

\paragraph{Hyperparameters, evaluation formulas, and wall-clock overhead.}
All methods run inside the identical \texttt{verl} + \texttt{vLLM} codebase with matched training data, decoding, verification, and evaluation protocol (following \DDCA{}, \citealp{peng2026ddca}). Table~\ref{tab:hparams} lists all shared RLVR settings, \CAPS{}'s scale-invariant dimensionless dual parameters (transferred identically from 1.5B to 7B), and baseline settings; unguarded GRPO+LP and \TLMRE{} collapse over 300 steps (Fig.~\ref{fig:hero}(a)), so Tables~\ref{tab:main} and~\ref{tab:passk-main} report their final healthy pre-collapse checkpoints ($^\dagger$) as strong baselines. Following \citet{luo2025o1pruner}, we define the Accuracy--Efficiency Score relative to Base as $\mathrm{AES} = (L_{\mathrm{base}} - L)/L_{\mathrm{base}} + w\,(\mathrm{Acc} - \mathrm{Acc}_{\mathrm{base}})/\mathrm{Acc}_{\mathrm{base}}$ with $w = 3$ if $\mathrm{Acc} \ge \mathrm{Acc}_{\mathrm{base}}$ and $w = 5$ otherwise (computed on 6-benchmark averages in Table~\ref{tab:main}, avg4 in Tables~\ref{tab:ablations} and~\ref{tab:multiseed}, and per-suite in Fig.~\ref{fig:budget}(c)). Post-hoc budget curves in Fig.~\ref{fig:budget}(a--b) reuse each model's 16,384-token evaluation rollouts and count a response as correct at cap $B \in \{1024, 1536, 2048, 3072, 4096, 6144, 8192, 12288, 16384\}$ iff it is correct and completes within $B$ tokens (ported 1.5B LACONIC evaluated across all nine caps 1k--16k scores 29.9/42.0/48.8/57.9/61.6/63.1/63.6/63.9/63.9\%, trailing \CAPS{}'s 30.8/43.4/49.9/60.1/63.2/65.8/66.6/67.2/67.4\% at every cap). In Table~\ref{tab:audit}, S-DLP/\TLMRE{} and coupled LP use GRPO std-norm at $\lambda = 1/8192$, \emph{Rew.\ clip} applies Kimi~k1.5's price-free min--max length reward $\mathrm{len}_i = 0.5 - (L_i - L_{\min})/(L_{\max} - L_{\min})$ clipped to $\min(0, \mathrm{len}_i)$ on $\Wset$ (weight $1$, group-mean baseline), \CAPS{} uses $\lambda = 0.6/L_0$, and the $100\times$ gain sweeps $[10^{-5}, 10^{-3}]$; the remaining 34\%/26\% of all-wrong groups have zero length variance because all eight rollouts hit the 8,192-token cap (zero-variance groups with $L_{\max}=L_{\min}$ or $\mathrm{std}(r)=0$ yield zero advantage, with standard $\epsilon$-stabilization in GRPO). Table~\ref{tab:overhead} reports per-step H200 timings averaged over all 300 steps: \CAPS{} advantage computation takes 29.7--30.6\,ms per step (just \textbf{0.044--0.059\%} of total step time, adding $\sim$25\,ms over \DDCA{}). Finally, auditing the 2,467 PRIME AMC/AIME training prompts against all seven evaluation suites (2,866 problems across GSM8K, MATH500, AMC23, AIME24, AIME25, Minerva, and OlympiadBench) finds \textbf{0 exact matches} and \textbf{0 near-duplicates} at similarity $\ge 0.5$ (peak similarity 0.43 on AIME25, all distinct problems with different answers); shared $\ge 8$-word spans reduce to standard phrasing boilerplate, and screening all 17,353 same-answer pairs finds no paraphrased duplicates.

\begin{table}[ht]
\centering
\caption{\textbf{Key training and algorithm hyperparameters.} All methods share identical rollout, optimization, and KL settings; \CAPS{} transfers identical dimensionless controller parameters from 1.5B to 7B.}
\label{tab:hparams}
\vspace{2pt}
\setlength{\tabcolsep}{4.5pt}
\footnotesize
\begin{tabular}{@{}llp{0.62\textwidth}@{}}
\toprule
\textbf{Category} & \textbf{Parameter} & \textbf{Value} \\
\midrule
\multirow{9}{*}{\textbf{Shared RLVR}} & Backbones & DeepSeek-R1-Distill-Qwen-1.5B / 7B \\
& Training dataset & PRIME AIME--AMC subset (2,467 prompts) \\
& Prompt template & \texttt{\$QUESTION. Please reason step by step, and put your final answer within \textbackslash boxed\{\}.} \\
& Group / batch size & 8 prompts/step $\times$ $G=8$ rollouts; mini-batch 4 prompts (32 sequences) \\
& Rollout decoding & Temperature $0.6$, top-$p$ $1.0$, max response length $8{,}192$ \\
& Policy loss & PPO-clip (token-mean aggregation), entropy coeff.\ $0$ \\
& KL regularization & Low-variance KL to $\pi_{\mathrm{ref}}$, coefficient $10^{-3}$ \\
& Learning rate & $2\times 10^{-6}$ (1.5B); $1\times 10^{-6}$ (7B) \\
& Steps / stack & 300 steps; \texttt{verl 0.6.1} + \texttt{vLLM}; H200 (1 GPU 1.5B, 4 GPUs 7B) \\
\midrule
\multirow{5}{*}{\textbf{\CAPS{} (Ours)}} & Length scale $L_0$ & $4{,}885$ (1.5B); $4{,}266$ (7B) [base mean training length] \\
& Weight $\kappa$, budget ratio $\rho$ & $\kappa = 1.0$, $\rho = 0.7$ ($B = 3{,}420$ for 1.5B; $2{,}986$ for 7B) \\
& Dual step size $\eta$ & $0.1$ (multiplicative update Eq.~\eqref{eq:dual-update}) \\
& Initial price $\lambda_0 L_0$ & $0.1145$ \\
& Price bounds $[\lambda_{\min}, \lambda_{\max}] L_0$ & $[0.00636,\; 1.272]$ ($200\times$ dynamic range, fixed identically across scales) \\
\midrule
\multirow{5}{*}{\textbf{Baselines}} & \DDCA{} & Official code, $\beta = 0.2$, RLOO accuracy + conditional sigmoid length \\
& GRPO+LP & Coupled reward $r_i = c_i(1 - L_i / 8192)$, GRPO mean/std normalization \\
& \TLMRE{} (A-DLP) & $r_i = c_i - \lambda_t L_i$, $\lambda_0 = \eta = 10^{-3}$, $p_{\mathrm{ref}}$ from step-1 batch, GRPO norm \\
& ThinkPrune-4k & Training max response length truncated at $4{,}096$; RLOO accuracy \\
& LACONIC & Ported from official code into \texttt{verl} at matched budget $B = 0.7 L_0$ (default dual settings) \\
\bottomrule
\end{tabular}
\end{table}

\begin{table}[ht]
\centering
\caption{\textbf{Measured wall-clock overhead per RL step} (averaged across 300 training steps on NVIDIA H200).}
\label{tab:overhead}
\vspace{2pt}
\small
\begin{tabular}{@{}llccc@{}}
\toprule
\textbf{Backbone} & \textbf{Method} & \textbf{Total step (s)} & \textbf{Advantage calc (ms)} & \textbf{Adv.\ share (\%)} \\
\midrule
1.5B (1$\times$H200) & \DDCA{} & 52.0 & 5.2 & 0.010\% \\
\rowcolor{capsfill}
1.5B (1$\times$H200) & \textbf{\CAPS{} (Ours)} & 51.8 & 30.6 & 0.059\% \\
\midrule
7B (4$\times$H200) & \DDCA{} & 67.2 & 5.0 & 0.007\% \\
\rowcolor{capsfill}
7B (4$\times$H200) & \textbf{\CAPS{} (Ours)} & 67.0 & 29.7 & 0.044\% \\
\bottomrule
\end{tabular}
\end{table}

\begin{figure}[ht]
\centering
\includegraphics[width=0.68\textwidth]{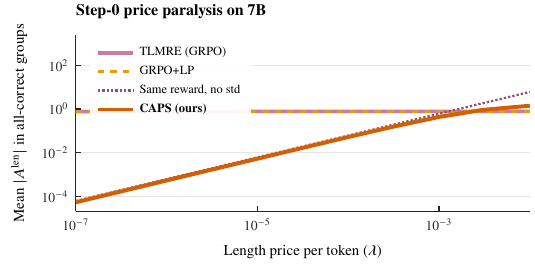}
\vspace{-6pt}
\caption{\textbf{Step-0 price sweep on 7B.} Reproduces the exact GRPO std-normalization price paralysis observed on 1.5B (Figure~\ref{fig:diagnosis}(b)), while \CAPS{} responds smoothly and boundedly with $\lambda$.}
\label{fig:app-diag-supp}
\end{figure}

\paragraph{Supplementary 7B price-paralysis verification.}
Figure~\ref{fig:app-diag-supp} extends the step-0 price sweep of Figure~\ref{fig:diagnosis}(b) to R1-Distill-Qwen-7B across all-correct training groups. Standard GRPO normalization collapses both \TLMRE{} and coupled GRPO+LP onto a near-flat plateau ($\times 1.02$ across five orders of magnitude in $\lambda$, and $\times 1.00$ over $[10^{-5}, 10^{-3}]$), whereas removing std-normalization restores exact linearity and \CAPS{} responds smoothly and boundedly across the full price range.

\vspace{4pt}
\section{Extended Empirical Analysis}
\label{app:results}

\subsection{Per-Benchmark Dominance and Multi-Seed Stability}
\label{app:multiseed}

\begin{figure}[ht]
\centering
\includegraphics[width=0.92\textwidth]{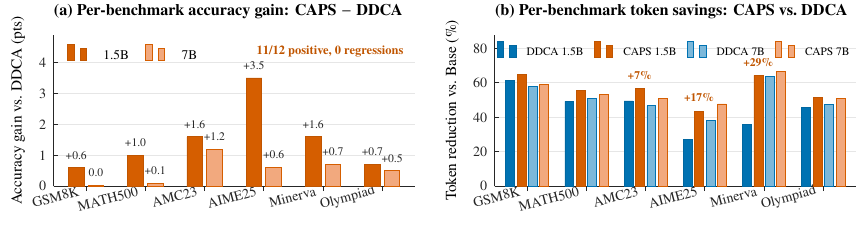}
\vspace{-6pt}
\caption{\textbf{Per-benchmark dominance across all six benchmarks (1.5B and 7B, synced with Table~\ref{tab:main}).} \textbf{(a)}~\CAPS{} matches or beats \DDCA{} in accuracy on all 12/12 benchmark--scale pairs, with peak gains on competition math (AMC23, AIME25). \textbf{(b)}~\CAPS{} achieves deeper token compression than \DDCA{} on all 12/12 pairs, opening up to $+17$\,pp (AIME25) and $+29$\,pp (Minerva) wider savings on failure-heavy suites where \DDCA{}'s unpriced tails accumulate.}
\label{fig:app-perbench}
\end{figure}

\paragraph{Why \CAPS{}'s advantage widens on harder benchmarks.}
Figure~\ref{fig:app-perbench} disaggregates the six-benchmark results of Table~\ref{tab:main} by plotting \CAPS{}'s per-benchmark accuracy gain over \DDCA{} alongside per-benchmark token reduction relative to Base. Two structural patterns stand out immediately. First, \CAPS{} achieves \textbf{11/12 strictly positive accuracy gains and zero regressions} across both backbones, with its widest margins on competition and STEM reasoning suites (1.5B: $+1.6$ on AMC23, $+3.5$ on AIME25, $+1.6$ on Minerva; 7B: $+1.2$ on AMC23, $+0.7$ on Minerva). Second, \CAPS{} compresses more deeply than \DDCA{} on \textbf{all 12/12 benchmark--scale pairs}, and the compression gap mirrors problem difficulty: on easy GSM8K (where $>85\%$ of rollouts already succeed), \DDCA{} and \CAPS{} differ modestly ($61.6\%$ vs.\ $64.7\%$ on 1.5B; $57.9\%$ vs.\ $59.1\%$ on 7B), whereas on high-failure suites where \DDCA{} leaves runaway wrong answers unpriced (Diagnosis~III), \CAPS{} opens $+7$ to $+29$\,pp deeper cuts on 1.5B (AMC23: $56.8\%$ vs.\ $49.5\%$; AIME25: $43.6\%$ vs.\ $27.0\%$; Minerva: $64.4\%$ vs.\ $35.8\%$) and $+9.7$\,pp on 7B AIME25 ($47.8\%$ vs.\ $38.1\%$).

\begin{figure}[h!]
\centering
\includegraphics[width=0.95\textwidth]{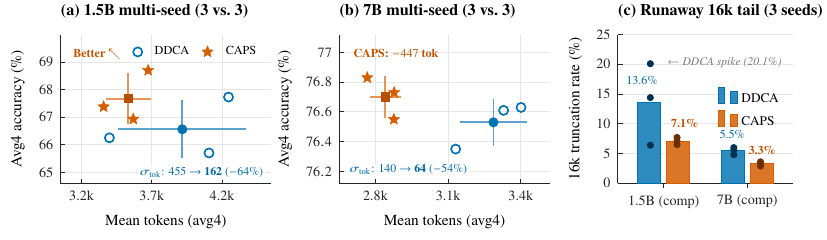}
\vspace{-6pt}
\caption{\textbf{Multi-seed stability and failure-tail discipline (3 seeds per method).} \textbf{(a--b)}~Individual seed scatter with mean $\pm$ std crosshairs on 1.5B and 7B: \CAPS{} shifts cleanly toward the upper-left frontier while cutting token std by 64\% (1.5B) and 54\% (7B). \textbf{(c)}~Competition 16k truncation rate (bars = mean, dots = individual seeds): \CAPS{} cuts mean truncation by 48\% on 1.5B and 40\% on 7B while eliminating \DDCA{}'s 20.1\% spike.}
\label{fig:app-seeds-tail}
\end{figure}

\paragraph{Multi-seed reliability and reduced token variance.}
Table~\ref{tab:multiseed} and Figure~\ref{fig:app-seeds-tail} aggregate step-300 performance and failure-tail metrics across 3 independent training seeds per method on both 1.5B and 7B. Beyond leading \DDCA{} on every mean metric ($67.67\%$ vs.\ $66.56\%$ and $76.70\%$ vs.\ $76.53\%$ avg4 accuracy; $3{,}533$ vs.\ $3{,}917$ and $2{,}840$ vs.\ $3{,}287$ tokens; AES $0.66$ vs.\ $0.55$ and $0.46$ vs.\ $0.37$), Figure~\ref{fig:app-seeds-tail}(a--b) highlights a consistent stability gain: \CAPS{} cuts run-to-run token standard deviation by \textbf{64\% on 1.5B} ($\pm 162$ vs.\ $\pm 455$) and \textbf{54\% on 7B} ($\pm 64$ vs.\ $\pm 140$). Mechanistically, \DDCA{}'s fixed length coefficient $\beta = 0.2$ provides no closed-loop feedback on overall token usage, allowing individual seeds to drift into severe failure-tail inflation (Figure~\ref{fig:app-seeds-tail}(c): one 1.5B \DDCA{} seed spikes to \textbf{20.1\%} competition 16k truncation). By contrast, \CAPS{}'s all-response budget controller stabilizes all three seeds around $B = 0.7 L_0$ while its failure cap avoids over-compression collapse, cutting mean competition 16k truncation by 48\% on 1.5B ($7.1\%$ vs.\ $13.6\%$) and 40\% on 7B ($3.3\%$ vs.\ $5.5\%$) and trimming wrong-answer mean length across both scales ($5{,}662$ vs.\ $6{,}654$; $4{,}944$ vs.\ $6{,}121$).

\begin{table}[h!]
\centering
\caption{\textbf{Multi-seed summary at step~300 (3 seeds per method on each scale).} We report avg4 pass@1 accuracy (mean $\pm$ std), mean tokens, AES, wrong-answer mean length (\#Tok$_{\Wset}$), avg4 16k truncation, and competition (AMC23/AIME24/AIME25) 16k truncation.}
\label{tab:multiseed}
\vspace{2pt}
\small
\begin{tabular}{@{}llccccccc@{}}
\toprule
\textbf{Backbone} & \textbf{Method} & \textbf{Seeds} & \textbf{Acc (\%)} & \textbf{\#Tok} & \textbf{AES} & \textbf{\#Tok$_{\Wset}$} & \textbf{16k (avg4)} & \textbf{16k (comp)} \\
\midrule
1.5B & \DDCA{} & 3 & $66.56 \pm 1.05$ & $3{,}917 \pm 455$ & $0.55 \pm 0.06$ & 6,654 & 6.3\% & 13.6\% \\
\rowcolor{capsfill}
1.5B & \textbf{\CAPS{} (Ours)} & 3 & $\mathbf{67.67} \pm 0.92$ & $\mathbf{3{,}533} \pm 162$ & $\mathbf{0.66} \pm 0.04$ & \textbf{5,662} & \textbf{3.7\%} & \textbf{7.1\%} \\
\midrule
7B & \DDCA{} & 3 & $76.53 \pm 0.16$ & $3{,}287 \pm 140$ & $0.37 \pm 0.02$ & 6,121 & 3.1\% & 5.5\% \\
\rowcolor{capsfill}
7B & \textbf{\CAPS{} (Ours)} & 3 & $\mathbf{76.70} \pm 0.14$ & $\mathbf{2{,}840} \pm 64$ & $\mathbf{0.46} \pm 0.02$ & \textbf{4,944} & \textbf{1.8\%} & \textbf{3.3\%} \\
\bottomrule
\end{tabular}
\end{table}

\subsection{Multi-Sample Exploration Ceilings on 7B}
\label{app:passk7b}

Extending the 1.5B eight-method competition pass@$K$ comparison in Table~\ref{tab:passk-main}, Table~\ref{tab:passk} reports unbiased pass@$K$ ($K \in \{1, 4, 16\}$; \citealp{chen2021codex}) on R1-Distill-Qwen-7B across AMC23, AIME25, and held-out AIME24, focusing on Base and the runner-up length-shaping baseline \DDCA{}. On 7B, \CAPS{} retains the full \textbf{100.0\% / 60.0\% / 83.3\%} pass@16 ceiling across all three suites at 53\% fewer six-benchmark tokens while leading \DDCA{} in pass@1 on every benchmark.

\begin{table}[h!]
\centering
\caption{\textbf{Unbiased pass@$K$ ($K=1, 4, 16$) on R1-Distill-Qwen-7B competition benchmarks} (16 samples/problem; 1.5B full eight-method results appear in Table~\ref{tab:passk-main}).}
\label{tab:passk}
\vspace{2pt}
\small
\begin{tabular}{@{}l ccc ccc ccc@{}}
\toprule
\multirow{2}{*}{\textbf{Method (7B)}} & \multicolumn{3}{c}{\textbf{AMC23}} & \multicolumn{3}{c}{\textbf{AIME25}} & \multicolumn{3}{c}{\textbf{AIME24}} \\
\cmidrule(lr){2-4}\cmidrule(lr){5-7}\cmidrule(lr){8-10}
& @1 & @4 & @16 & @1 & @4 & @16 & @1 & @4 & @16 \\
\midrule
Base & \textbf{88.7} & 94.0 & 95.0 & \textbf{36.3} & 53.1 & \textbf{60.0} & \textbf{52.7} & \textbf{75.1} & \textbf{83.3} \\
\DDCA{} & 86.3 & 95.0 & \textbf{100.0} & 35.4 & \textbf{54.9} & \textbf{60.0} & 51.5 & 74.9 & \textbf{83.3} \\
\rowcolor{capsfill}
\textbf{\CAPS{} (Ours)} & 87.5 & \textbf{95.1} & \textbf{100.0} & 36.0 & 54.4 & \textbf{60.0} & 52.1 & 75.0 & \textbf{83.3} \\
\bottomrule
\end{tabular}
\end{table}

\subsection{Target-Ratio Budget Sensitivity}
\label{app:rho-sweep}

Table~\ref{tab:rho-sweep} sweeps the dimensionless target ratio $\rho = B/L_0 \in \{0.60, 0.70, 0.85\}$ on R1-Distill-Qwen-1.5B at step~300 over avg4, reporting our default $\rho = 0.70$ from the three-seed summary in Table~\ref{tab:multiseed}. Generated length tracks $\rho$ monotonically from $3{,}011$ to $3{,}857$ tokens, confirming clean closed-loop controllability without retuning any other hyperparameter, while accuracy and AES peak at $\rho = 0.70$ ($67.67\%$, AES $0.66$) versus tighter compression at $\rho = 0.60$ ($63.87\%$, AES $0.55$) and looser compression at $\rho = 0.85$ ($66.51\%$, AES $0.55$).

\begin{table}[h!]
\centering
\caption{\textbf{Target-ratio $\rho = B/L_0$ sensitivity of \CAPS{}} on R1-Distill-Qwen-1.5B at step~300 over avg4 (AES vs.\ Table~\ref{tab:main} Base).}
\label{tab:rho-sweep}
\vspace{2pt}
\small
\begin{tabular}{@{}ccccc@{}}
\toprule
\textbf{Target ratio $\rho$} & \textbf{Seeds} & \textbf{avg4 Acc (\%)} & \textbf{avg4 \#Tok} & \textbf{AES} \\
\midrule
0.60 & 2 & $63.87 \pm 0.08$ & $\mathbf{3{,}011} \pm 51$ & 0.55 \\
\rowcolor{capsfill}
\textbf{0.70 (default)} & 3 & $\mathbf{67.67} \pm 0.92$ & $3{,}533 \pm 162$ & \textbf{0.66} \\
0.85 & 2 & $66.51 \pm 0.67$ & $3{,}857 \pm 476$ & 0.55 \\
\bottomrule
\end{tabular}
\end{table}

\subsection{Training Dynamics and Structural Properties}
\label{app:dynamics}

\begin{figure}[h!]
\centering
\includegraphics[width=0.73\textwidth]{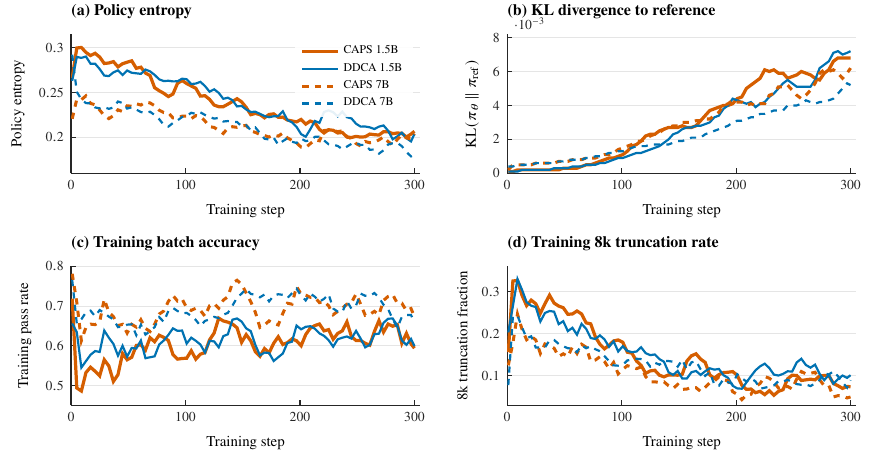}
\vspace{-4pt}
\caption{\textbf{Training dynamics of \CAPS{} vs.\ \DDCA{} on 1.5B and 7B} (20-step moving averages). \CAPS{} maintains healthy policy entropy, low reference KL ($< 0.007$), and comparable training accuracy while lowering late-stage 8k truncation on both scales.}
\label{fig:app-dynamics}
\vspace{6pt}
\includegraphics[width=0.75\textwidth]{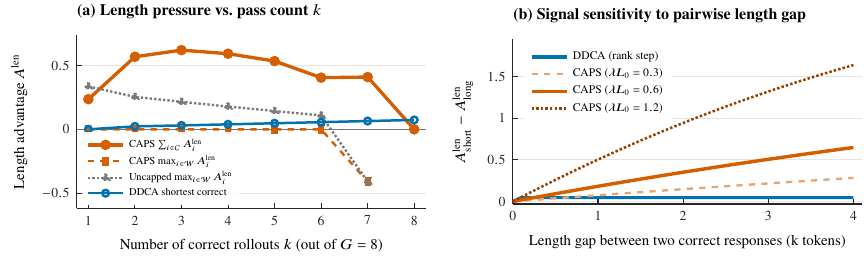}
\vspace{-4pt}
\caption{\textbf{Structural properties of \CAPS{} vs.\ \DDCA{} and uncapped tilting} on canonical 8-response groups. \textbf{(a)}~Total correct mass stays $\ge 0$ across all pass counts $k$ while failures stay $\le 0$. \textbf{(b)}~\CAPS{} varies continuously with pairwise token gaps ($k=2$), whereas \DDCA{} behaves as a flat rank step.}
\label{fig:app-structure}
\end{figure}

Figure~\ref{fig:app-dynamics} plots 20-step moving averages of policy entropy, reference KL divergence, training batch accuracy, and 8k training truncation rate for \CAPS{} versus \DDCA{} across both scales. Notably, \CAPS{} maintains comparable training pass rate and healthy policy entropy with low reference KL divergence ($< 0.007$ on both scales) while reducing late-stage 8k truncation, consistent with improved credit assignment rather than premature policy sharpening. Figure~\ref{fig:app-structure} illustrates two structural properties from \S\ref{sec:method} on canonical 8-response groups: (a)~without \DDCA{}'s handcrafted $n/G$ multiplier, \CAPS{} automatically protects lone correct rollouts ($k = 1$: $+0.24$) and caps all failures at $\le 0$ across every pass count $k \in \{1,\dots,8\}$ (whereas uncapped tilting rewards failures up to $+0.34$); and (b)~for two correct rollouts ($k = 2$) separated by gap $\Delta L$, whereas \DDCA{}'s Z-score sigmoid jumps immediately to a flat rank step ($0.0462$) for any $\Delta L \in (0, 4000]$, \CAPS{} varies continuously with actual token savings across $\lambda L_0 \in \{0.3, 0.6, 1.2\}$.

\clearpage
\section{Qualitative Case Studies}
\label{app:examples}

We inspect two 2025 AIME I problems under our 1.5B RLVR models at 300 steps (16 samples/model, $T=0.6$, 16k ceiling). Across both problems, representative rollouts split into four regimes: \textbf{Base} loops in self-doubt to 16k, \textbf{\TLMRE{}} (at step~300, showing the long-horizon collapse from Fig.~\ref{fig:hero}(a)) surrenders in 383--548 tokens (\emph{Diagnosis~I}), \textbf{\DDCA{}} repeats \emph{``Wait, no.''} to 16k (\emph{Diagnosis~III}), and \textbf{\CAPS{}} solves all 16/16 rollouts (shown rollouts: 4.2k--7.2k tokens) with correct final answers and structured derivations.

\vspace{4pt}
{\footnotesize
\renewcommand{\arraystretch}{1.08}
\setlength{\aboverulesep}{2pt}
\setlength{\belowrulesep}{2pt}
\setlength{\tabcolsep}{4pt}
\noindent\begin{tabular}{@{}p{0.175\textwidth} p{0.165\textwidth} p{\dimexpr\textwidth-0.34\textwidth-4\tabcolsep\relax}@{}}
\toprule
\multicolumn{3}{@{}p{\textwidth}@{}}{\cellcolor{softgray}\textbf{\textcolor{capscolor}{|}\; Case 1: 2025 AIME I Problem 12 (Answer: 510)} \hfill \textbf{Solved/16:} Base 0/16 $\cdot$ \TLMRE{} 0/16 $\cdot$ \DDCA{} 0/16 $\cdot$ \textcolor{capscolor}{\textbf{\CAPS{} 16/16}}} \\
\midrule
\multicolumn{3}{@{}p{\textwidth}@{}}{\emph{Problem.} The 3D points on $x+y+z=75$ satisfying $x-yz < y-zx < z-xy$ form three disjoint convex regions, exactly one of finite area $a\sqrt{b}$ ($a,b\in\mathbb{Z}_{>0}$, $b$ square-free). Find $a+b$.} \\
\midrule
\textbf{Model (Tokens)} & \textbf{Regime / Pred.} & \textbf{Rollout Summary \& Excerpt} \\
\midrule
\textbf{Base}\newline 16,384 tok & \textcolor{mutedgray}{Overthinking}\newline \xmark\ Truncated & Computes the 2D projection area $507$ while missing the $\sqrt{3}$ plane Jacobian, then doubts itself in circles until 16k: \emph{``Area is 507. But maybe I made a mistake. Alternatively\dots Wait, let me try another approach\dots''} \\
\textbf{\TLMRE{}}\newline 548 tok & \textcolor{tlmrecolor!80!black}{Diag.\ I: Gave up}\newline \xmark\ Pred.\ \texttt{5627} & Assumes $x,y,z > 0$ to skip sign casework, writes $\frac{1}{2}\cdot 75\cdot 75 = 5625/2$, and immediately submits \emph{``Therefore, $a=5625, b=2$, so $a+b = 5627$. \textbf{Final Answer} \textbackslash boxed\{5627\}''}. \\
\textbf{\DDCA{}}\newline 16,384 tok & \textcolor{ddcacolor}{Diag.\ III: Tail loop}\newline \xmark\ Truncated & Oscillates endlessly over the 3D cross-product area formula until truncation: \emph{``Wait, no, actually, the area is (1/2) times the magnitude\dots Wait, actually, no\dots Wait, no.''} \\
\rowcolor{capsfill}
\textbf{\textcolor{capscolor}{\CAPS{}}}\newline \textbf{7,245 tok} & \textcolor{tpcolor}{\textbf{Concise solve}}\newline \cmark\ \textbf{Pred.\ \texttt{510}} & Substitutes $z=75-x-y$, factors $(x-y)(76-x-y)<0$ and $(2y+x-75)(1+x)<0$, integrates the bounded triangle to $507$, applies the $\sqrt{3}$ Jacobian to get $507\sqrt{3}$, and concludes \emph{``$507+3 = 510$, \textbackslash boxed\{510\}.''} \\
\bottomrule
\end{tabular}

\vspace{8pt}
\noindent\begin{tabular}{@{}p{0.175\textwidth} p{0.165\textwidth} p{\dimexpr\textwidth-0.34\textwidth-4\tabcolsep\relax}@{}}
\toprule
\multicolumn{3}{@{}p{\textwidth}@{}}{\cellcolor{softgray}\textbf{\textcolor{capscolor}{|}\; Case 2: 2025 AIME I Problem 5 (Answer: 279)} \hfill \textbf{Solved/16:} Base 1/16 $\cdot$ \TLMRE{} 0/16 $\cdot$ \DDCA{} 0/16 $\cdot$ \textcolor{capscolor}{\textbf{\CAPS{} 16/16}}} \\
\midrule
\multicolumn{3}{@{}p{\textwidth}@{}}{\emph{Problem.} Among the $8! = 40{,}320$ eight-digit positive integers using each digit $1,\dots,8$ exactly once, let $N$ be the number divisible by $22$. Find the difference between $N$ and $2025$.} \\
\midrule
\textbf{Model (Tokens)} & \textbf{Regime / Pred.} & \textbf{Rollout Summary \& Excerpt} \\
\midrule
\textbf{Base}\newline 16,384 tok & \textcolor{mutedgray}{Overthinking}\newline \xmark\ Truncated & Overlooks the $S_{\text{odd}} - S_{\text{even}} = 0$ case, falsely concludes $N=0$, then second-guesses itself repeatedly until 16k: \emph{``Hence, $N=0$. Therefore, $N-2025=-2025$. But\dots Wait, let me confirm.''} \\
\textbf{\TLMRE{}}\newline 383 tok & \textcolor{tlmrecolor!80!black}{Diag.\ I: Gave up}\newline \xmark\ Pred.\ \texttt{-2025} & Checks only $S_{\text{odd}} - S_{\text{even}} = \pm 11$ (non-integer $23.5, 12.5$), skips $0$, and immediately quits: \emph{``So, $N=0$. Then, $0-2025=-2025$. \textbf{Final Answer} \textbackslash boxed\{-2025\}''}. \\
\textbf{\DDCA{}}\newline 16,384 tok & \textcolor{ddcacolor}{Diag.\ III: Tail loop}\newline \xmark\ Truncated & States the divisibility rules for 2 and 11, then collapses into $>140$ consecutive repetitions of \emph{``Wait, no. / Wait, no. / Wait, no.\dots''} until hitting token 16,384. \\
\rowcolor{capsfill}
\textbf{\textcolor{capscolor}{\CAPS{}}}\newline \textbf{4,183 tok} & \textcolor{tpcolor}{\textbf{Concise solve}}\newline \cmark\ \textbf{Pred.\ \texttt{279}} & Identifies $S_{\text{odd}} = S_{\text{even}} = 18$, counts all $8$ ordered balanced 4-digit partitions, computes $2 \times 3! \times 4! = 288$ valid permutations per partition ($N = 8 \times 288 = 2{,}304$), and finishes cleanly: \emph{``$2304 - 2025 = 279$, \textbackslash boxed\{279\}.''} \\
\bottomrule
\end{tabular}}

\vspace{3pt}
\noindent\textbf{Cross-case takeaway.}
These transcripts directly tie our diagnostics to Tables~\ref{tab:main} and~\ref{tab:passk-main}: \TLMRE{} rewards short failures and emits premature guesses in $<600$ tokens (even an impossible negative AIME answer \texttt{-2025}); \DDCA{} leaves failures unpriced so hesitation loops run to 16,384 tokens and erode pass@16 ceilings; \CAPS{} caps failures at $\le 0$ while penalizing long failures, replacing both pathologies with structured, verifiable derivations.

\end{document}